%% file: ResidentFPS_arXiv.tex
\documentclass[10pt,letterpaper,journal]{IEEEtran}
\input{paper_setup}

\makeatletter
\let\ResidentFPSSavedMakeTitle\maketitle
\let\ResidentFPSSavedInternalMakeTitle\@maketitle
\let\ResidentFPSSavedThanks\thanks
\makeatother
\newskip\ResidentFPSSuppFloatsep
\newskip\ResidentFPSSuppTextfloatsep
\ResidentFPSSuppFloatsep=\floatsep
\ResidentFPSSuppTextfloatsep=\textfloatsep

\usepackage[protrusion=false,expansion=true,stretch=20,shrink=20,step=1]{microtype}
\AddToHook{env/figure/begin}{\microtypesetup{expansion=false}}
\AddToHook{env/figure*/begin}{\microtypesetup{expansion=false}}
\AddToHook{env/table/begin}{\microtypesetup{expansion=false}}
\AddToHook{env/table*/begin}{\microtypesetup{expansion=false}}
\AddToHook{env/algorithm/begin}{\microtypesetup{expansion=false}}

\title{\fontsize{18}{24}\selectfont\ResidentFPSTitle}
\begin{document}
\widowpenalty=10000
\maketitle
\input{main_body}

\FloatBarrier
\makeatletter
\global\@colroom\@colht
\global\vsize\@colht
\makeatother
\begingroup
\vspace{-8pt}
\input{references_main}

\endgroup
\clearpage
\microtypesetup{expansion=false}
\setlength{\floatsep}{\ResidentFPSSuppFloatsep}
\setlength{\textfloatsep}{\ResidentFPSSuppTextfloatsep}
\setlength{\dblfloatsep}{7pt plus 2pt minus 2pt}
\setlength{\dbltextfloatsep}{10pt plus 2pt minus 2pt}
\raggedbottom
\setcounter{section}{0}
\renewcommand{\thesection}{S\arabic{section}}
\renewcommand{\theHsection}{supp.\arabic{section}}
\makeatletter
\let\maketitle\ResidentFPSSavedMakeTitle
\let\@maketitle\ResidentFPSSavedInternalMakeTitle
\let\thanks\ResidentFPSSavedThanks
\let\ResidentFPSFunding\@undefined
\makeatother
\title{\fontsize{18}{24}\selectfont
  {\fontsize{12}{14}\selectfont Supplementary Material for}\\[2pt]
  \ResidentFPSTitle}
\maketitle
\setcounter{table}{5}
\setcounter{equation}{18}
\setcounter{figure}{5}
\input{supplementary_body}
\FloatBarrier
\makeatletter
\global\@colroom\@colht
\global\vsize\@colht
\makeatother
\IEEEtriggeratref{3}
\input{references_supplementary}

\end{document}

%% file: paper_setup.tex
\usepackage{amsmath,amssymb,booktabs,multirow}
\usepackage{algorithm}
\usepackage{algpseudocode}
\usepackage{graphicx}
\usepackage{xcolor}
\usepackage{url}
\usepackage{xr-hyper}
\usepackage{hyperref}
\hypersetup{hidelinks}
\usepackage{array}
\usepackage{tabularx}
\usepackage{cite}
\usepackage{textcomp}
\usepackage{stfloats}
\usepackage{placeins}

\definecolor{residentblue}{HTML}{2F6BDE}
\definecolor{exactgreen}{HTML}{159D8C}
\definecolor{warningorange}{HTML}{D55E00}
\newcommand{\method}{ResidentFPS}
\newcommand{\exactyes}{\textcolor{exactgreen}{\ensuremath{\checkmark}}\,Yes}
\newcommand{\exactno}{\textcolor{red!75!black}{\ensuremath{\times}}\,No}
\newcommand{\exactref}{Reference}

\newcommand{\ResidentFPSTitle}{ResidentFPS: Cross-Platform Ordered-Exact Farthest Point Sampling\\\mbox{via Resident Dataflows}}

\author{Mingfan Zhao, Jisheng Zhang, Wendong Mao,~\IEEEmembership{Member,~IEEE},
and Zhongfeng Wang,~\IEEEmembership{Fellow,~IEEE}%
\ifdefined\ResidentFPSFunding\thanks{\ResidentFPSFunding}\fi%
\thanks{Mingfan Zhao, Jisheng Zhang, Wendong Mao, and Zhongfeng Wang are with the School of
Integrated Circuits, Shenzhen Campus of Sun Yat-sen University, Shenzhen 518107, China (e-mail:
\{zhaomf7,zhangjsh56\}@mail2.sysu.edu.cn;
\{maowd,wangzf83\}@mail.sysu.edu.cn).}%
\thanks{Corresponding authors: Zhongfeng Wang and Wendong Mao.}}

%% file: main_body.tex
\begin{abstract}
Hierarchical point-cloud networks repeatedly downsample points before local feature aggregation, making sampling important to spatial coverage and model execution efficiency. Farthest point sampling (FPS) provides greedy coverage, but its $O(NM)$ work grows with input size and sampling budget. Moreover, every new center depends on an exhaustive nearest-distance update and deterministic global reduction, serializing the recurrence. To address this challenge, we propose \mbox{\method{}} for ordered-exact acceleration of the complete 32-bit floating-point (FP32) recurrence through resident dataflows. It retains coordinates and nearest-distance state across rounds and executes all $N(M-1)$ updates through parallel per-round scans. Hierarchical reduction applies the reference comparator to reproduce the ordered index sequence. This principle supports graphics processing units (GPUs) and field-programmable gate arrays (FPGAs), with capacity-aware exact fallback on GPUs. Experiments on an RTX 2080 Ti demonstrate $2.984\times$--$3.559\times$ full-forward speedups across four workloads on the S3DIS and ScanNet datasets, with reference task accuracy preserved. Without retiming or refitting, the fixed PointNeXt-L policy transfers to an RTX 4090, reaching $3.063\times$ and $3.770\times$. FPGA-board validation confirms that all output sequences match the FPS-CUDA reference exactly. At $N=8{,}192$ and $M=2{,}800$, relative to the matched external-state endpoint with eight processing elements, fully resident execution cuts end-to-end board-call latency by $48.261\times$ and measured traffic through the HP0 high-performance port by $4{,}189\times$. The source code will be made available at github.com/MingfanZhao/ResidentFPS.
\end{abstract}


\section{Introduction}

\IEEEPARstart{P}{oint-cloud} models directly process irregular 3-D observations and are widely used for 3-D classification and semantic segmentation. Many hierarchical architectures build multiscale representations by repeatedly downsampling points before neighborhood grouping and local feature aggregation~\cite{qi2017pointnetpp,qian2022pointnext,deng2023pointvector}. In the PointNet++ lineage and many later hierarchical models, farthest point sampling (FPS) is a common sampling operator within set abstraction because its farthest-first traversal provides spatial coverage. With initialization, FP32 evaluation order, and tie handling fixed, FPS produces a deterministic ordered sequence of centers for subsequent grouping stages.

The reference FPS operator obtains this coverage through a dependent greedy recurrence. After the initial center, each of the remaining $M-1$ rounds updates the nearest distance of all $N$ input points and selects one global farthest point before the next round begins. The complete reference recurrence therefore performs all $N(M-1)$ distance updates, $M-1$ ordered global selections, and $O(NM)$ work. Point updates within a round admit parallel execution, but the committed center creates a strict dependence between consecutive rounds.

Existing approaches reduce sampling cost under different semantic contracts. Learned and task-adaptive methods change the sampling objective or selection mechanism and may require training~\cite{dovrat2019learning,lang2020samplenet,yan2020pointasnl,nezhadarya2020adaptive}. Among accelerated FPS designs, AMB-FPS uses approximate block-wise streams. FlashFPS reduces executed sampling work through candidate and iteration pruning, reuses sampling results across layers, and permits an ordered sequence different from the reference~\cite{zhou2024multistream,fu2026flashfps}. Related work also explores density-adaptive multi-stage voxel search in FMS-FPS and distribution-aware dynamic filtering in PTrAcc, each under its respective sampling contract~\cite{guo2026fmsfps,lian2023ptracc}.
These approaches reduce cost through different objectives, search spaces, or executed work. Methods that permit a different sequence provide useful speed--quality operating points. When a center or its position in the output sequence changes, position-wise compatibility with a fixed deployed reference must be evaluated rather than inferred. Such changes can propagate to subsequent neighborhood grouping, making task-level evaluation necessary for the intended model and workload. Ordered drop-in replacement requires the same index at every output position.

A second line of work seeks to retain FPS results under a declared contract. QuickFPS and FuseFPS report unchanged sampling results, and NS-FPS argues equivalence to vanilla FPS under its stated conditions~\cite{han2023quickfps,han2023fusefps,zheng2026nsfps}. RadiusFPS applies conservative spherical-voxel pruning under a fixed initialization and tie policy~\cite{yu2026radiusfps}. CertSkip-FPS preserves the ordered reference sequence through certified safe update skipping~\cite{zhao2026certskip}. Together, these studies show that bounds, reformulation, conservative pruning, and certified skipping can reduce executed work while retaining their declared output semantics.

Ordered exactness requires a complete operator contract. The initial index and distance state, executed FP32 evaluation order, equal-distance tie rule, and reference reduction order all affect the ordered sequence. Equality of an unordered set or equivalence under one contract does not by itself establish position-wise equality to another deployed implementation. The next center also remains dependent on the completed state of the current round. Each round must preserve state, coordinate parallel updates, and expose one global winner under the reference total order. Any reduction in search or update work must establish that the selected winner cannot change. For a complete-recurrence design that executes every update, the central systems problem is to organize reused state and exhaustive parallel scans efficiently while preserving deterministic reduction.

\begin{figure}[!t]
  \centering
  \includegraphics[width=0.90\columnwidth]{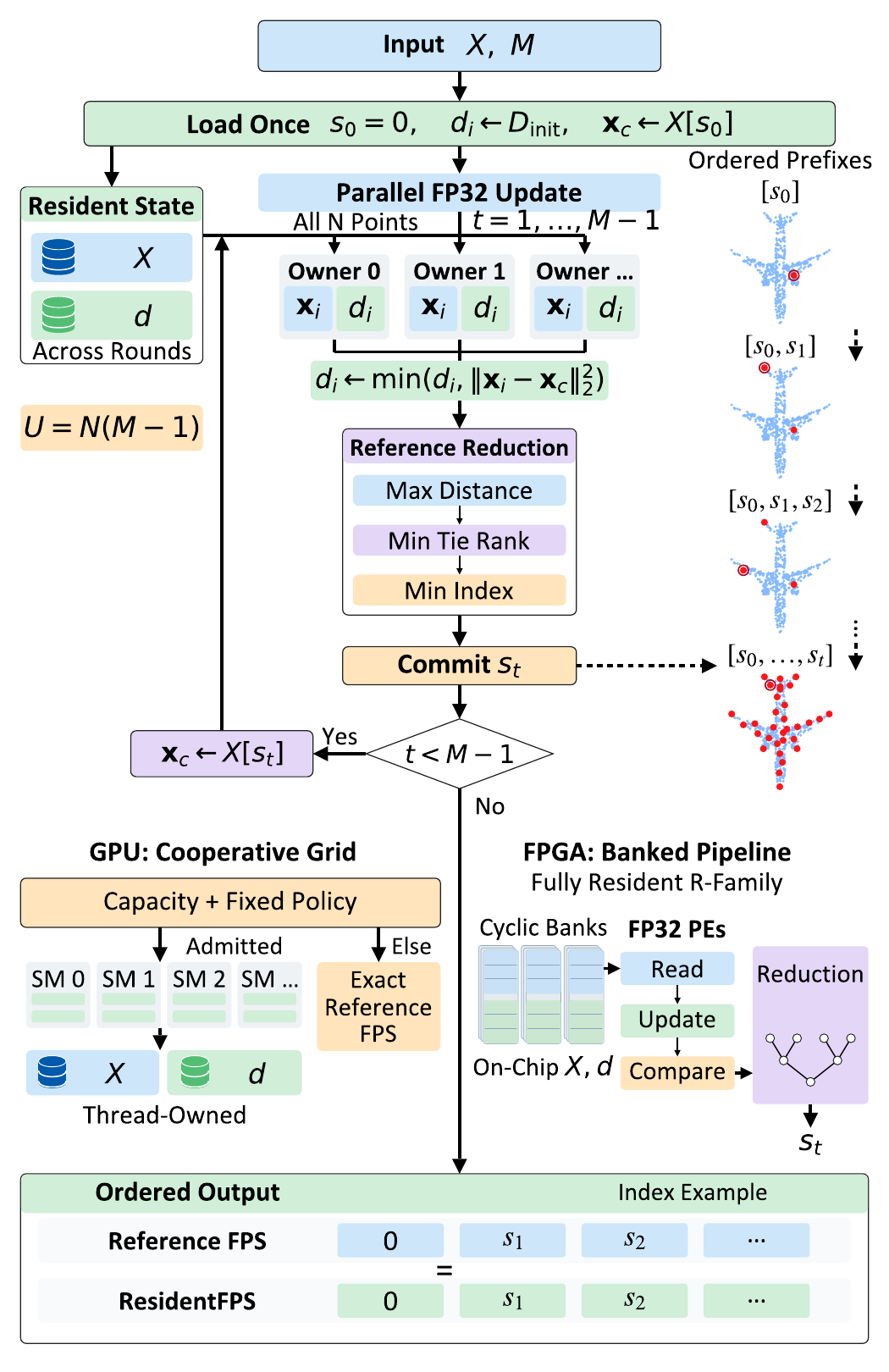}
  \caption{\textbf{ResidentFPS ordered-exact execution flow.} Assigned point coordinates are loaded and nearest-distance state is initialized once, and both remain resident across rounds. Each round performs all $N$ FP32 updates, reference-ordered reduction, and center commitment, with center feedback to the next round. GPU execution uses capacity-aware routing to a cooperative grid or exact fallback, while FPGA execution uses a banked pipeline. Ordered output matches the reference index at every position. The right-hand examples show prefixes from one frozen $N=8{,}192$, $M=2{,}800$ resident call, with red rings marking the latest centers. Point-cloud context is subsampled only for display.}
  \label{fig:crossarch}
\end{figure}

To address this challenge, we propose ResidentFPS for ordered-exact acceleration of the complete FP32 recurrence. It keeps assigned point coordinates and nearest-distance state resident across dependent rounds, parallelizes point updates within each exhaustive scan, and applies the reference comparator through deterministic hierarchical reduction. ResidentFPS executes all $N(M-1)$ updates and preserves the complete ordered sequence under the declared contract. Figure~\ref{fig:crossarch} summarizes one-time initialization, the shared update--reduce--commit loop with center feedback, and the corresponding GPU and FPGA mappings.

The contributions are:

\begin{itemize}
  \item We define an ordered-exact FP32 contract and a resident execution principle that keeps the full $O(NM)$ recurrence while making the reference tie order explicit at every reduction level.
  \item We realize the principle as a capacity-bounded cooperative GPU grid with a fixed protective fallback, and as a banked FPGA dataflow with parameterized FP32 processing elements and deterministic round control.
  \item On the RTX 2080 Ti, the GPU design gives PointNeXt-L and PointVector-L full-forward speedups of $2.9844\times$ and $3.0091\times$ on S3DIS, and $3.5586\times$ and $3.5240\times$ on ScanNet. The fixed PointNeXt-L policy transfers to an RTX 4090 and gives $3.0630\times$ and $3.7699\times$ speedups on the two datasets. All checked ResidentFPS stage outputs remain ordered-exact.
  \item The FPGA design closes a layered evidence chain over six base configurations and 29,480 formal board invocations. Resident PE scaling reaches $7.3334\times$ end-to-end speedup. A separate matched-PE8 H1--PR8--R8 ablation places the partial-residency point strictly between the endpoints in all 40 matched groups and links state placement to the measured latency and HP0-traffic changes.
\end{itemize}

\section{Related Work}

\subsection{Point-Cloud Sampling and FPS Acceleration}

Starting from a fixed initial center, FPS repeatedly selects the point farthest from the selected set. This farthest-first traversal is a classical method for metric covering~\cite{gonzalez1985clustering}. PointNet++ established FPS as a common sampling operator within set abstraction, and PointNeXt and PointVector retain hierarchical sampling~\cite{qi2017pointnetpp,qian2022pointnext,deng2023pointvector}. Other point-cloud backbones use grids, random sampling, or serialized neighborhoods~\cite{thomas2019kpconv,hu2020randlanet,zhao2021pointtransformer,wu2024ptv3}. The evaluated models and reference CUDA operator come from OpenPoints~\cite{qian2023openpoints}. Learned and task-adaptive methods provide another route to downsampling. S-NET learns task-specific simplification followed by matching. SampleNet introduces a differentiable relaxation. PointASNL and critical-point downsampling adapt selected locations or point importance~\cite{dovrat2019learning,lang2020samplenet,yan2020pointasnl,nezhadarya2020adaptive}. These methods change the sampling objective or selection mechanism and may require training.

FPS accelerators reduce sampling work under different semantic contracts. FMS-FPS uses density-adaptive multi-stage voxel search, and PTrAcc applies distribution-aware dynamic filtering, each under its sampling contract~\cite{guo2026fmsfps,lian2023ptracc}. AMB-FPS adopts approximate block-wise streams~\cite{zhou2024multistream}. FlashFPS reduces sampling work through candidate and iteration pruning, reuses sampling results across network layers, and permits an ordered sequence different from the reference~\cite{fu2026flashfps}.
A second group seeks to retain FPS results under a declared contract. QuickFPS uses bucket-level bounds and reports unchanged sampling results~\cite{han2023quickfps}. FuseFPS combines sampling-driven KD-tree construction with bucket sampling and also reports an unchanged result~\cite{han2023fusefps}. NS-FPS reformulates cache updates as neighbor search and argues equivalence to vanilla FPS under its stated conditions~\cite{zheng2026nsfps}. RadiusFPS applies conservative spherical-voxel pruning under a fixed initialization and tie policy~\cite{yu2026radiusfps}. CertSkip-FPS preserves the ordered reference sequence through spatial certificates and safe update skipping~\cite{zhao2026certskip}.

The stated sampling contract determines the scope of each preservation result. Returning the same unordered set does not establish ordered compatibility. A different center order can change the ordered inputs to subsequent grouping, and equal-distance ties can select different indices under a different parallel reduction tree. Methods permitting different sequences are compared on a speed--task-quality frontier, while \emph{ordered-exact} denotes position-wise equality to the evaluated reference. \method{} executes the complete recurrence and preserves the reference index at every output position under its declared numerical contract, with the same sampling budget and initial index.

\subsection{GPU and FPGA Execution Techniques}

Persistent kernels can retain state across dependent work, and their benefit depends on the workload~\cite{gupta2012persistent}. The torch-fps implementation retains coordinates and nearest-distance state across FPS rounds in its Triton kernel for small inputs~\cite{yu2026torchfps}. CUDA cooperative groups provide grid-wide synchronization subject to cooperative-launch capacity restrictions~\cite{nvidia2026cuda}. For FPS, these primitives must support dependent round execution and one deterministic global winner. \method{} combines a queried cooperative-launch capacity bound with the deterministic reference comparator. Because workload shapes favor different GPU kernels, its dispatcher uses coefficients fixed before test evaluation. Calls passing both capacity and fixed routing checks enter the resident cooperative kernel, and all others use the exact reference operator.

On FPGAs, high-level synthesis exposes pipelining, banking, and replicated processing elements while retaining a software-like functional description~\cite{cong2011hls,amd2025vitis}. PointAcc and MARS target broader point-cloud workloads by reducing irregular mapping and off-chip movement~\cite{lin2021pointacc,yang2023mars}. PointAcc includes a standard greedy FPS flow within a full-network accelerator rather than reporting a standalone FPS workload--latency pair. FMS-FPS reports physical-FPGA results for its multi-stage voxel algorithm under a distinct workload, device, and timing boundary~\cite{guo2026fmsfps}. PTrAcc evaluates its dynamic FPS inside a broader network context~\cite{lian2023ptracc}. Together, these studies show the importance of pipelining and data movement across distinct point-cloud operating points. \method{} retains banked state across dependent rounds and applies the reference total order at local and global reductions, mapping the same resident execution principle to FPGA.

\section{Methodology and Architecture}
\label{sec:method}

ResidentFPS accelerates the complete FPS recurrence by retaining point coordinates and nearest-distance state across rounds, parallelizing point updates, and applying the reference comparator through hierarchical reduction. This shared execution principle maps to a cooperative GPU grid and a banked FPGA dataflow. We first specify the ordered-exact contract that both realizations preserve.

\subsection{Ordered-Exact FPS Contract}

The contract fixes float32 coordinates, $s_0=0$, the reference initialization constant $D_{\mathrm{init}}=10^{10}$, the squared-distance expression, and a deterministic reference tie rank $\rho_{\mathrm{ref}}$. Equal-distance candidates are resolved by the lexicographic key $\kappa_{\mathrm{ref}}(i)=(\rho_{\mathrm{ref}}(i),i)$, with the point index as the final tie breaker. After the first center,
\begin{equation}
d_i^{(0)}=\min\!\left(D_{\mathrm{init}},
\lVert\mathbf{x}_i-\mathbf{x}_{s_0}\rVert_2^2\right).
\label{eq:nearest}
\end{equation}
For $t=1,\ldots,M-1$, let the reference-ordered maximizer be
\begin{equation}
D_t=\max_{0\leq k<N}d_k^{(t-1)},\qquad
s_t=\underset{i:\,d_i^{(t-1)}=D_t}{\arg\min}\ \kappa_{\mathrm{ref}}(i).
\label{eq:tie}
\end{equation}
For $t=1,\ldots,M-2$, the state required by the next selection is updated by
\begin{equation}
d_i^{(t)}=\min\!\left(d_i^{(t-1)},
\lVert\mathbf{x}_i-\mathbf{x}_{s_t}\rVert_2^2\right).
\label{eq:update}
\end{equation}

The evaluated contract further fixes $B=1$, finite FP32 coordinates in an array-of-structures layout, and the floating-point operation order
\begin{align}
p_x&=\operatorname{FMUL}(\Delta x,\Delta x),\\
p_{xy}&=\operatorname{FMA}(\Delta y,\Delta y,p_x),\\
\delta_i&=\operatorname{FMA}(\Delta z,\Delta z,p_{xy}).
\label{eq:distance-order}
\end{align}
The output is an ordered integer-index sequence. The evaluated CUDA interface stores signed 32-bit indices, while the FPGA interface stores uint32 indices. Under this finite-input contract and the evaluated reference reduction order, ordered exactness requires equality at every sequence position.

\subsection{Resident Execution Principle}

The recurrence contains two kinds of dependence. Across rounds, $s_t$ cannot be selected before every $d_i^{(t-1)}$ has been considered. Within one round, the $N$ point updates are independent until the final selection. Let $W$ denote the number of execution owners, and partition $\mathcal I_N=\{0,\ldots,N-1\}$ into fixed, disjoint ownership sets $\Omega_w$. Each owner retains $\mathbf{x}_i$ and its nearest-distance state for every $i\in\Omega_w$. Let $\delta_{\mathrm{FP32}}(i,j)$ denote the squared distance between $\mathbf{x}_i$ and $\mathbf{x}_j$ evaluated in the fixed FMUL/FMA order above. The resident round recurrence is
\begin{equation}
\begin{aligned}
\mathcal I_N
&\equiv\{0,\ldots,N-1\}
=\biguplus_{w=0}^{W-1}\Omega_w,\\
r_i^{(0)}&=D_{\mathrm{init}},\\
r_i^{(t)}
&=\min\!\left(r_i^{(t-1)},
\delta_{\mathrm{FP32}}(i,s_{t-1})\right),\\[-2pt]
&\hspace{3em}i\in\Omega_w,\quad 1\leq t<M,\\
r_i^{(t)}&=d_i^{(t-1)},\quad 1\leq t<M.
\end{aligned}
\label{eq:resident-state}
\end{equation}
Resident round $t$ therefore updates from the committed center $s_{t-1}$, and its state equals the reference state used to select $s_t$. Write $\mathbf r^{(t)}=(r_i^{(t)})_{i\in\mathcal I_N}$ and analogously $\mathbf d^{(t-1)}=(d_i^{(t-1)})_{i\in\mathcal I_N}$.

Let $\mathcal W_+=\{w\mid\Omega_w\neq\varnothing\}$, and let $\mathcal B(A;\mathbf v)$ return the reference-ordered winner of a nonempty index set $A$. The local and global selections satisfy
\begin{equation}
\begin{aligned}
\mathcal B(A;\mathbf v)
&=\underset{\substack{i\in A:\\v_i=\max_{j\in A}v_j}}{\arg\min}
\ \kappa_{\mathrm{ref}}(i),\quad A\neq\varnothing,\\
c_w^{(t)}
&=\mathcal B(\Omega_w;\mathbf r^{(t)}),
\quad w\in\mathcal W_+,\\
s_t
&=\mathcal B\!\left(
\{c_w^{(t)}\mid w\in\mathcal W_+\};
\mathbf r^{(t)}\right)\\
&=\mathcal B(\mathcal I_N;\mathbf r^{(t)})\\
&=\mathcal B(\mathcal I_N;\mathbf d^{(t-1)}).
\end{aligned}
\label{eq:hierarchical-reduction}
\end{equation}
The key $\kappa_{\mathrm{ref}}$ defines a total order. Reducing the local winners therefore returns the same winner as a direct reduction over the complete index set, and the identity applies recursively at every reduction level.

Every resident round updates all $N$ point states, so the full update count remains
\begin{equation}
U=N(M-1).
\label{eq:update-count}
\end{equation}

The GPU and FPGA realizations instantiate Eqs.~\eqref{eq:resident-state} and~\eqref{eq:hierarchical-reduction} with architecture-specific ownership and reduction hierarchies. The GPU realization is bounded by an occupancy guard with exact fallback. The compiled FPGA realization supports $N\leq8192$ and $M\leq2800$. Figures~\ref{fig:mechanism} and~\ref{fig:fpga-dataflow} detail these realizations.

\subsection{Cooperative GPU Realization}
\label{sec:gpu}

\subsubsection{Resident cooperative execution}

\begin{figure*}[!t]
  \centering
  \includegraphics[width=0.95\textwidth]{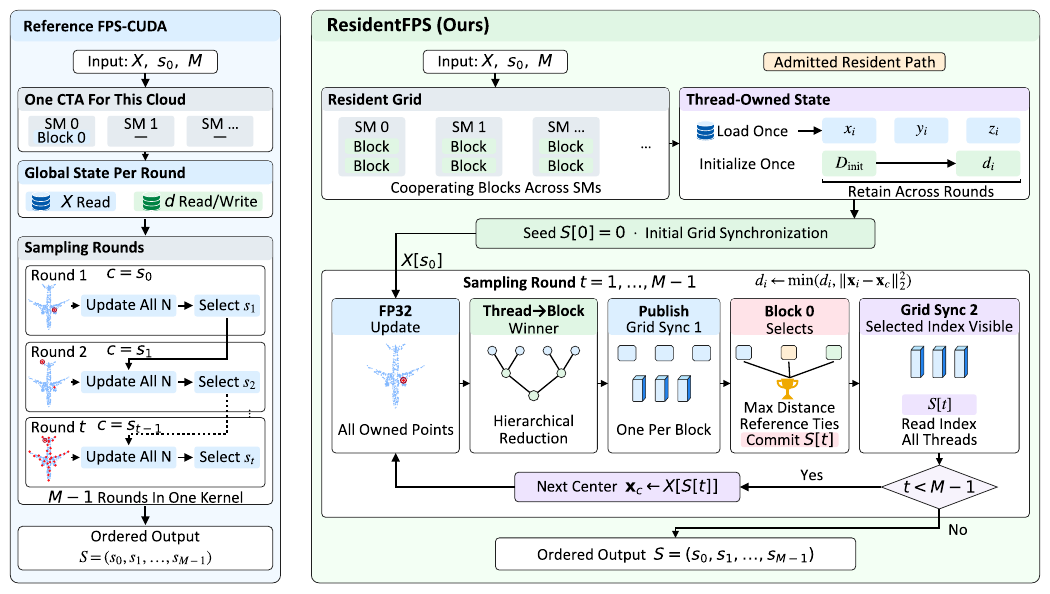}
  \caption{\textbf{Reference FPS-CUDA and ResidentFPS GPU execution flow.} For $B=1$, FPS-CUDA maps one cloud to one CUDA thread block (CTA), while an admitted ResidentFPS call uses a cooperative grid with thread-owned coordinates and nearest-distance state retained across rounds. Both paths complete all $M-1$ rounds within one kernel invocation and perform all $N(M-1)$ FP32 point updates. ResidentFPS applies the reference comparator through hierarchical reduction. In each round, the first grid synchronization exposes block candidates for block~0 selection and commitment. The second exposes the committed index for center feedback. Both paths return the same index at every output position. SM placement and the illustrated $4\!\to\!2\!\to\!1$ reduction tree are schematic.}
  \label{fig:mechanism}
\end{figure*}

The GPU mapping in Fig.~\ref{fig:crossarch} shows the cooperative-launch capacity check, fixed routing policy, cooperative grid, and exact reference fallback. Figure~\ref{fig:mechanism} follows the complete single-CTA reference path and the admitted ResidentFPS cooperative path from input to ordered output. The ResidentFPS flow makes cooperative-grid mapping, retained thread-owned state, per-round hierarchical selection, synchronization boundaries, and next-center feedback explicit. Algorithm~\ref{alg:residentfps} and Eqs.~\eqref{eq:capacity}--\eqref{eq:union} specify the host-side capacity and routing contract. For $B=1$, the evaluated reference implementation launches one CUDA block for the batch item and advances the $M-1$ dependent sampling rounds inside that block. With $T$ threads per block and $I$ points per thread, the resident grid uses
\begin{equation}
K_{\mathrm{req}}=\left\lceil\frac{N}{TI}\right\rceil
\label{eq:blocks}
\end{equation}
blocks. Our evaluated kernel uses $T=256$ and $I=4$. A strided mapping assigns point $i$ so that every valid point has one owner. Each thread loads its owned point coordinates and initializes the associated nearest-distance state once. These values remain thread-local for all $M-1$ sampling iterations. The prefixes in Fig.~\ref{fig:crossarch} are shown after center commitment. Thus, $[s_0,\ldots,s_t]$ contains $t+1$ centers. In Fig.~\ref{fig:mechanism}, round $t$ begins with $s_0,\ldots,s_{t-1}$, updates from $s_{t-1}$, and then commits $s_t$.

At the start of each resident iteration, every owner applies Eq.~\eqref{eq:resident-state} using the most recently committed center. The case $t=1$ realizes Eq.~\eqref{eq:nearest}, and later rounds reproduce Eq.~\eqref{eq:update} under the stated index alignment. Equation~\eqref{eq:hierarchical-reduction} then selects the next center with the reference comparator. A shared-memory reduction emits one candidate per block. The first grid synchronization publishes these candidates. Threads in block~0 apply the reference comparator, and block~0 thread~0 writes $S[t]$. The second synchronization makes this index visible grid-wide. Each thread then reads $S[t]$ and fetches the corresponding center coordinates from the input array for the next round. For an eligible layer, one cooperative-kernel invocation repeats this sequence for all $M-1$ rounds.

Algorithm~\ref{alg:residentfps} complements the ResidentFPS path in Fig.~\ref{fig:mechanism} by separating the host-side safety and routing decisions from the device-side cooperative loop. ResidentFPS retains the original sampling budget and executes all $N(M-1)$ reference distance updates. Its acceleration comes from resident state and parallel execution mapping. The arithmetic complexity remains $O(NM)$.

\begin{algorithm}[!t]
\caption{Protective dispatch and cooperative \method{} execution}
\label{alg:residentfps}
\begin{algorithmic}[1]
\Require Points $X\in\mathbb{R}^{B\times N\times3}$ and sample budget $M$
\Require Tile parameters $T,I$ and fixed routing policy $\Pi$
\Ensure Ordered center sequence $S=(s_0,\ldots,s_{M-1})$
\Function{Dispatch}{$X,M,T,I,\Pi$}
  \If{$B\neq1$}
    \State \Return \Call{ReferenceFPS}{$X,M$}
  \EndIf
  \State $K_{\mathrm{req}}\gets\lceil N/(TI)\rceil$
  \State Query $P$ and target-kernel occupancy $R(T,I)$
  \State $K_{\max}\gets P\,R(T,I)$
  \If{$K_{\mathrm{req}}>K_{\max}$}
    \State \Return \Call{ReferenceFPS}{$X,M$}
  \EndIf
  \If{$\operatorname{route}_{\mathrm{R}}(B,N,M,K_{\mathrm{req}},K_{\max};\Pi)\neq\mathrm{Resident}$}
    \State \Return \Call{ReferenceFPS}{$X,M$}
  \EndIf
  \State \Return \Call{ResidentKernel}{$X_0,M,T,I,K_{\mathrm{req}}$}
\EndFunction
\Procedure{ResidentKernel}{$X,M,T,I,K$}
  \State Assign $i=g+qKT$, $q=0,\ldots,I-1$, to global thread $g$
  \ForAll{valid owned points $i$ in parallel}
    \State Load $\mathbf{x}_i$ and set $d_i\gets D_{\mathrm{init}}$
  \EndFor
  \State Grid thread~0 writes $S[0]\gets0$
  \State \Call{GridSync}{} \Comment{publish initialization}
  \State $\mathit{old}\gets S[0]$
  \For{$t=1,\ldots,M-1$}
    \ForAll{valid owned points $i$ in parallel}
      \State $d_i\gets\min(d_i,\lVert\mathbf{x}_i-\mathbf{x}_{\mathit{old}}\rVert_2^2)$
    \EndFor
    \State Each thread selects its best owned candidate using the reference comparator
    \State Each block reduces and publishes one candidate $(v_b,j_b)$
    \State \Call{GridSync}{} \Comment{publish all block candidates}
    \If{block $0$}
      \State Reduce $\{(v_b,j_b)\}_{b=0}^{K-1}$ with the reference comparator
      \State Grid thread~0 writes $S[t]$
    \EndIf
    \State \Call{GridSync}{} \Comment{make the selected index visible grid-wide}
    \State $\mathit{old}\gets S[t]$
  \EndFor
  \State \Return $S$
\EndProcedure
\end{algorithmic}
\end{algorithm}

\subsubsection{Cooperative capacity contract}

A cooperative grid is valid only if all of its blocks can be simultaneously resident. Let $P$ be the number of streaming multiprocessors and let $R(T,I)$ be the maximum active target-kernel blocks per SM reported by the CUDA occupancy query. We admit the resident path only if
\begin{equation}
K_{\mathrm{req}}\leq K_{\max}=P\,R(T,I),
\qquad C_{\mathrm{points}}=K_{\max}TI.
\label{eq:capacity}
\end{equation}
The launch code checks Eq.~\eqref{eq:capacity} before calling the cooperative kernel. On the evaluated RTX 4090, $P=128$ and $R=6$, giving $K_{\max}=768$ and a point capacity of $786{,}432$ for $T=256,I=4$. Capacity depends on the compiled kernel and GPU. It is queried rather than hard-coded.

\subsubsection{Fixed protective routing}

The dispatcher separates cooperative feasibility from profitability. Its fixed policy combines a protected threshold branch with a conservative analytical branch. The threshold branch selects the resident path when $B=1$, Eq.~\eqref{eq:capacity} holds, and $M\geq2800$. Define $n=N/10^5$, $m=M/10^4$, $w=NM/10^9$, $u=MK/10^6$, and $k=K/K_{\max}$. The analytical branch predicts reference and resident latency with nonnegative linear models:
\begin{align}
\widehat t_{0}&=\max\!\left(\epsilon,\boldsymbol\alpha^\top[1,n,m,w]\right),\\
\widehat t_{R}&=\max\!\left(\epsilon,\boldsymbol\beta^\top[1,n,m,u,k]\right).
\end{align}
Below the protected threshold, the analytical branch selects \method{} only if $N\geq2321$, $M\geq768$, and
\begin{equation}
\widehat t_R\leq\gamma\widehat t_0,\qquad \gamma=0.95.
\label{eq:router}
\end{equation}
The implementation evaluates the protected threshold first and consults the analytical branch only when that threshold is not met. Let $\mathcal F$ denote the conjunction of $B=1$ and cooperative feasibility, and define
\begin{align}
\mathcal Q={}&(M<2800)\wedge(N\geq2321)\wedge(M\geq768)\nonumber\\
&\wedge(\widehat t_R\leq0.95\widehat t_0).
\end{align}
The combined policy is
\begin{equation}
\operatorname{route}_{\mathrm{R}}=
\begin{cases}
R,&\mathcal F\wedge[(M\geq2800)\vee\mathcal Q],\\
\mathrm{Ref},&\text{otherwise.}
\end{cases}
\label{eq:union}
\end{equation}

\subsection{Banked FPGA Realization}
\label{sec:fpga}

\subsubsection{Banked resident state}

The FPGA mapping in Fig.~\ref{fig:crossarch} sketches the fully resident banked R-family. Figure~\ref{fig:fpga-dataflow} traces one invocation of the fully resident R-family from a PS-controlled launch and one-time state initialization through resident banked scanning, deterministic reduction, winner commitment, and final ordered-index writeback. The FPGA realization compiles the same recurrence for $\texttt{MAX\_N}=8192$ and $\texttt{MAX\_M}=2800$. Input coordinates arrive as little-endian FP32 AoS data. A one-time load distributes the coordinates into cyclic banks and initializes an equally banked nearest-distance array. For $P$ processing elements, point $i$ is assigned by
\begin{equation}
\operatorname{lane}(i)=i\bmod P,\qquad \operatorname{addr}(i)=\lfloor i/P\rfloor.
\label{eq:fpga-banking}
\end{equation}
The resident R1, R2, R4, and R8 configurations use the same FP32 arithmetic, initialization, comparator, AXI boundary, and output format. Only the processing-element count and corresponding banking factor change. With $N=8192$, R8 scans 1,024 bank positions per round. H0 is an unbanked one-lane control. H1 is an eight-PE ablation that moves coordinates and nearest-distance state through DDR during the dependent rounds. PR8 is a matched eight-PE intermediate point. It loads coordinates into on-chip cyclic banks but continues to read and write the nearest-distance state through DDR. H1, PR8, and R8 therefore distinguish coordinate-only residency from residency of both arrays while preserving the arithmetic and output contracts.

\subsubsection{Pipelined update and deterministic reduction}

\begin{figure*}[!t]
  \centering
  \includegraphics[width=0.95\textwidth]{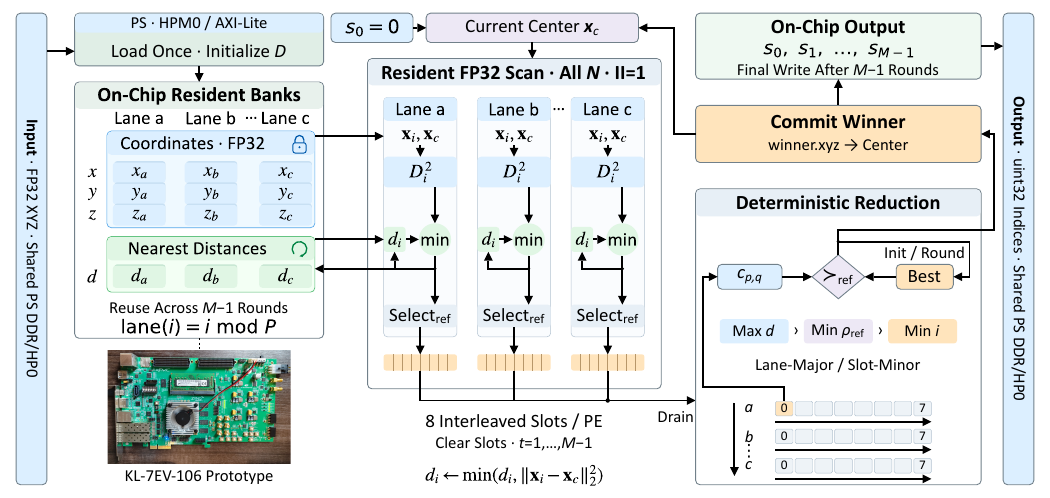}
  \caption{\textbf{Fully resident FPGA dataflow of ResidentFPS.} Under PS control, FP32 coordinates are loaded once from PS DDR through HP0 into cyclic on-chip banks, and nearest-distance state is initialized once. Both remain resident across all $M-1$ rounds. Each round performs an II=1 banked FP32 scan over all $N$ valid points, followed by deterministic reduction with the reference comparator. The winning index is buffered on chip, and its coordinates feed the next round. After all rounds, the complete ordered uint32 sequence is written through HP0 to PS DDR, matching the reference index at every position. The inset shows the KL-7EV-106 Ver.C prototype used for physical-board measurements.}
  \label{fig:fpga-dataflow}
\end{figure*}

Each processing element evaluates Eq.~\eqref{eq:distance-order}, updates its nearest-distance bank, and ranks candidates by the integer encoding of finite nonnegative FP32 distance, then by the reference tie rank and point index. Eight interleaved candidate slots per PE use this comparator and hide the feedback latency of the running maximum. The temporary slots are reset once per round. The coordinate banks and accumulated nearest-distance state remain resident across rounds. The resident-bank scan visits all $N$ valid points at II=1. After the scan pipeline drains, the controller initializes the round-best accumulator and visits candidates $c_{p,q}$ in lane-major, slot-minor order, where $p$ denotes the lane and $q\in\{0,\ldots,7\}$ denotes the slot. The same comparator selects the winner. The winning index is committed, and its coordinates become the center for the next round. The labeled lanes in Fig.~\ref{fig:fpga-dataflow} are representative, while $P$ remains a design parameter.

\subsubsection{Round controller and output commit}

After the scan pipelines drain, the controller reduces the candidate slots, appends the winning index to the on-chip output buffer, and feeds the coordinates carried by the winning candidate directly to the next center. It then starts the next round. This round transition provides the FPGA counterpart of the GPU's grid-wide round boundary. After all $M-1$ rounds, the complete ordered uint32 sequence is transferred from the on-chip output buffer to PS DDR.

\subsubsection{System and measurement boundary}

PS DDR supplies the input coordinates and receives the final ordered indices. During fully resident R8 execution, the active coordinate and nearest-distance arrays remain in on-chip cyclic banks. H1 and PR8 retain their separately defined external-state boundaries for the state-placement ablation. SmartConnect carries accelerator traffic through \texttt{S\_AXI\_HP0\_FPD}, while \texttt{M\_AXI\_HPM0\_FPD} controls the HLS core. The APM passively observes the same HP0 data path used by the accelerator. A free-running PL counter is sampled through GPIO before accelerator start and after the PS observes completion. The reported PL invocation cycle count is $\Delta C=C_1-C_0$. The PS accelerator interval brackets both complete GPIO reads together with launch and completion polling. The PS end-to-end interval additionally includes buffer initialization, cache maintenance, register setup, APM management, and output invalidation. A separate phase-marker timer records load, compute, and store intervals. Boot, bitstream configuration, SD loading, UART/JTAG transfer, host-side comparison, correctness validation, and logging are outside the end-to-end interval.
The design uses a 10-ns implementation target, and firmware reports a 99.99-MHz configured clock. PS \texttt{XTime} measures board-call latency. Mechanism analysis uses the PL counter and APM. Vivado power remains a post-route estimate.

\subsection{Correctness and Supported Domain}

The correctness argument follows by induction over the selected centers. Both realizations set $s_0=0$ and use the fixed FP32 distance order, so Eqs.~\eqref{eq:nearest} and~\eqref{eq:resident-state} give $r_i^{(1)}=d_i^{(0)}$. Assume $r_i^{(t)}=d_i^{(t-1)}$. Equation~\eqref{eq:hierarchical-reduction} applies the total order of Eq.~\eqref{eq:tie} at every reduction level and therefore selects the same $s_t$ as the reference. If $t<M-1$, updating from this common center through Eqs.~\eqref{eq:update} and~\eqref{eq:resident-state} establishes $r_i^{(t+1)}=d_i^{(t)}$. At $t=M-1$, the same reduction returns the final center and no subsequent state update is required. The induction therefore yields the same complete ordered sequence. Algorithm~\ref{alg:residentfps} realizes this index alignment by updating from $s_{t-1}$ at the beginning of the iteration that selects $s_t$. An unselected or infeasible GPU call returns the reference sequence directly.

The proof applies to the finite FP32 contract and reference comparator in Section~\ref{sec:method}. GPU execution uses batch size one and the queried cooperative-capacity condition in Eq.~\eqref{eq:capacity}, with exact reference fallback for other calls. FPGA execution covers batch size one, $N\leq8192$, and $M\leq2800$ under the synthesized storage and I/O contract. The experiments test random, tie, boundary, natural-network, and physical-device inputs within these declared domains. Other data types, arithmetic orders, batch sizes, capacities, or reference reductions require separate correctness validation.

\section{Experiments and Discussion}
\label{sec:experiments}

For readability, numerical results are rounded to the displayed precision, with additional decimal places retained for detailed comparisons. Speedups are computed from unrounded timing statistics using the aggregation protocol specified for each experiment.

\subsection{Platforms and Protocols}
\label{sec:setup}

\subsubsection{GPU platforms, networks, and data}

The RTX 2080 Ti is the main platform, running Python 3.7.16, PyTorch 1.10.1, CUDA 11.3, and sm75 extensions. We evaluate PointNeXt-L, PointVector-L, and PointNet++-SSG. For PointNeXt-L and PointVector-L, each backbone uses a frozen corpus containing nine S3DIS~\cite{armeni2016s3dis} inputs and nine ScanNet~\cite{dai2017scannet} inputs balanced over small, medium, and large sizes. Results are reported separately for each backbone--dataset workload. PointNet++-SSG follows a separate full-S3DIS-Area-5 task protocol.

We evaluate portability and conduct additional validation on the RTX 4090 with Python 3.9.16, PyTorch 2.1.2+cu118, CUDA 11.8, and native sm89 extensions. The cross-GPU study reuses the PointNeXt-L input tensors, checkpoint, routing policy, and model-coefficient files from the RTX 2080 Ti study. The policy and coefficients remain unchanged throughout evaluation. The RTX 4090 full-task evaluation covers all 68 S3DIS Area-5 clouds. A separate RTX 4090 external-sampler study uses nine S3DIS and nine ScanNet inputs, with speed--quality results reported in Supplementary Table~\ref{SM-tab:pareto}.

\subsubsection{GPU baselines and semantic classes}

We organize the GPU methods by sampling semantics. The OpenPoints/PointNet++ CUDA implementation, denoted FPS-CUDA, is the ordered-exact reference. CertSkip-FPS~\cite{zhao2026certskip}, evaluated using the CertBlock implementation, serves as an ordered-exact baseline. It follows the certification, fused-flat, and witness mechanisms of that study, and the paired comparisons use timing remeasured under the corresponding protocols. ResidentFPS executes every update in a cooperative multi-block grid and uses the fixed protected-threshold and analytical routing policy. These three implementations target the reference ordered sequence. The evaluated QuickFPS GPU adapter is classified as alternative-tie because its initialization or tie semantics differ from the reference. The source paper's unchanged-result designation applies to its hardware flow. FlashFPS-p25, FlashFPS-p50, and FlashFPS-p75 change candidate and iteration work and reuse samples. We report the ordered-exact, alternative-tie, and approximate classes separately.

\subsubsection{GPU timing and statistics}

The primary RTX 2080 Ti comparison evaluates seven methods with seven independent process trials for each backbone--dataset workload. For every scene and method, we run five warm-up forwards, 15 steady-state CUDA-event repeats, and five sampler-profile repeats. Latency is the arithmetic mean of the 63 scene--trial medians within one workload. Speedup is the sum of paired reference medians divided by the corresponding sum for the evaluated method. A 10,000-iteration paired cluster bootstrap resamples the nine source inputs, retaining all seven trials from each input as a group. The source input remains the statistical unit. Supplementary Table~\ref{SM-tab:uncertainty-2080} reports the forward-speedup confidence intervals for the S3DIS/PointNeXt-L comparison.

The RTX 4090 deployment study follows the same warm-up, steady-state, and sampler-profile counts with five independent trials, yielding 45 scene--trial medians per dataset. S3DIS and ScanNet are aggregated separately in the primary tables. The separate RTX 4090 external-sampler study contains 60 independent process cells and 540 scene--method--trial rows and follows the same scene-cluster bootstrap principle. FlashFPS-p25 contributes complete task-quality results to the RTX 4090 study and formal timing results to all four main RTX 2080 Ti workloads. For task evaluation, clouds are resampled and metrics are recomputed from merged confusion matrices. The shared archive supplies the reference, CertSkip-FPS, QuickFPS, and FlashFPS task records. The RTX 4090 studies add ResidentFPS timing under the matched deployment protocol and ResidentFPS outputs with position-wise equality checks under the separate full-task protocol. All methods use fixed checkpoints and sampling budgets through their intended adapters. Validation covers call counts, index ranges, duplicate counts, checkpoint loading, and ordered-output equality.

Across these studies, we distinguish steady forward, cold forward, sampler CUDA time, model CUDA time, and application wall time. The main speed claims use steady CUDA-event measurements and exclude diagnostic task-evaluation wall times. Mechanism analysis draws on source structure, capacity queries, stage events, allocation records, and the Amdahl check.

\subsubsection{FPGA platform and validation protocol}

The physical prototype uses a KL-7EV-106 Ver.C board with an XCZU7EV die. Vivado, Vitis, and Vitis HLS 2025.1 compile the six base systems and the PR8 partial-residency configuration using \texttt{xczu7ev-ffvc1156-2-i} as the build target under a 10-ns constraint. Each of the six variants passes the same 43-case host C++ regression, totaling 258 variant--case executions and 24,084 ordered positions. Directed C/RTL co-simulation separately validates H1 and R8 across six directed cases covering 109 ordered positions per variant. Functional-validation coverage is reported in directed cases, variant--case executions, and ordered positions.

The board matrix uses the two frozen operator vectors illustrated in Fig.~\ref{fig:ordered-prefixes}. D0 is the normalized ModelNet40 airplane vector. D1 takes the first 8,192 records from SemanticKITTI sequence 08 frame 000000 in source order, drops intensity, and retains the original coordinates~\cite{behley2019semantickitti}. D0 and D1 form the frozen input set for FPGA operator validation. At the main workload $(N,M)=(8192,2800)$, each input receives 10 warm-up invocations and 100 formal invocations per cold boot. C0 uses one Cortex-A53 thread with \texttt{-O3}, the same exhaustive FP32 recurrence, and the E0 comparator. Its timing includes state initialization and the complete FPS loop. FPGA PS end-to-end timing spans cache setup through output invalidation. Both measurements use preloaded inputs and preallocated buffers and exclude boot, bitstream configuration, SD loading, UART output, and ordered-index verification. PS end-to-end call time is the primary performance metric, with PL invocation cycles and APM traffic supporting mechanism analysis.

The formal matrix crosses six configurations, two inputs, and 20 legal $(N,M)$ pairs to form 240 matched groups. The remaining workload shapes use five warm-ups and 30 formal invocations. H0, R1, R2, and R4 use three formal cold boots, and H1 and R8 use five. Across this matrix, 29,480 formal invocations and 31,560,320 ordered positions are checked position by position against the fixed FPS-CUDA reference index sequence (E0). The wider audit records 43/43 valid cold boots and 280,812/280,812 strict checks with no failure. PR8 follows a separate campaign outside the six-configuration totals. Three pilot and five formal PR8 cold boots pass, and the five formal canonical UART0 logs contain 7,815 complete \texttt{PL\_RUN PASS} records, including 6,700 formal performance-matrix records. Re-parsing the H1, PR8, and R8 logs under a common accounting and aggregation protocol yields 20,100 formal performance records and 40 matched input--shape groups. Supplementary Table~\ref{SM-tab:fpga-protocol} details the predefined log-completeness rule and campaign accounting, together with the host, RTL, physical-board, same-SoC CPU, and implementation evidence.

\subsection{GPU Results}
\label{sec:results}

\subsubsection{Main-Platform Performance and Task Accuracy}

Table~\ref{tab:primary-gpu} combines matched RTX 2080 Ti model-forward timing with complete-split accuracy for four dataset--backbone workloads. Timing and accuracy use separate frozen corpora, with checkpoints and method-specific sampler settings fixed within each workload. FPS-CUDA, QuickFPS, FlashFPS, and CertSkip-FPS accuracies follow the frozen RTX 4090 complete-split matrix with fixed per-method evaluation seeds. ResidentFPS has direct paired RTX 2080 Ti complete-split evaluations against FPS-CUDA in all four workloads. Its S3DIS/PointNeXt-L entry uses the complete RTX 2080 Ti task archive. For the other three entries, paired evaluations match aggregate metrics, confusion matrices, final predictions, and every sampling index sequence generated during task evaluation. The corresponding archived FPS-CUDA task metrics are reported. CertSkip-FPS and ResidentFPS each match all 1{,}008 checked sampling-stage outputs in the timing study. Sampler-level breakdowns and forward-speedup confidence intervals appear in the supplementary material.

\begin{table*}[!t]
\caption{RTX 2080 Ti matched model-forward timing and complete-split semantic-segmentation accuracy across four dataset--backbone workloads.}
\label{tab:primary-gpu}
\centering
\scriptsize
\setlength{\tabcolsep}{1.7pt}
\renewcommand{\arraystretch}{1.02}
\begin{tabularx}{\textwidth}{@{}
>{\raggedright\arraybackslash}p{0.055\textwidth}
>{\raggedright\arraybackslash}p{0.085\textwidth}
>{\raggedright\arraybackslash}p{0.255\textwidth}
>{\centering\arraybackslash}p{0.095\textwidth}
>{\hsize=1.10\hsize\centering\arraybackslash}X
>{\hsize=1.10\hsize\centering\arraybackslash}X
>{\hsize=0.85\hsize\centering\arraybackslash}X
>{\hsize=0.90\hsize\centering\arraybackslash}X
>{\hsize=0.90\hsize\centering\arraybackslash}X
>{\hsize=1.15\hsize\centering\arraybackslash}X@{}}
\toprule
Dataset & Backbone & Method
& \multicolumn{1}{c}{Ordered-exact}
& \multicolumn{1}{c}{Latency (ms)}
& \multicolumn{1}{c}{Speedup}
& \multicolumn{1}{c}{OA (\%)} & \multicolumn{1}{c}{mAcc (\%)}
& \multicolumn{1}{c}{mIoU (\%)} & \multicolumn{1}{c}{$\Delta$mIoU (pp)} \\
\midrule
\multirow{14}{*}{S3DIS}
& \multirow{7}{*}{PointNeXt-L}
& FPS-CUDA (NeurIPS'17)~\cite{qi2017pointnetpp} & \exactref & 715.969 & 1.0000$\times$ & 90.09 & 75.76 & 69.33 & 0.00 \\
& & QuickFPS-GPU (TCAD'23)~\cite{han2023quickfps}$^{\dagger}$ & \exactno & 341.034 & 2.0994$\times$ & 90.08 & 75.76 & 69.30 & $-0.03$ \\
& & FlashFPS-p25 (DAC'26)~\cite{fu2026flashfps} & \exactno & 426.299 & 1.6795$\times$ & 90.05 & 75.70 & 69.21 & $-0.12$ \\
& & FlashFPS-p50 (DAC'26)~\cite{fu2026flashfps} & \exactno & 250.954 & 2.8530$\times$ & 90.00 & 75.60 & 69.13 & $-0.20$ \\
& & FlashFPS-p75 (DAC'26)~\cite{fu2026flashfps} & \exactno & \textbf{141.877} & \textbf{5.0464}$\times$ & 89.92 & 75.48 & 69.01 & $-0.32$ \\
\cmidrule(lr){3-10}
& & CertSkip-FPS (AAAI'27, accepted)~\cite{zhao2026certskip} & \exactyes & 406.862 & 1.7597$\times$ & 90.09 & 75.76 & 69.33 & 0.00 \\
& & \textbf{ResidentFPS (Ours)} & \exactyes & \textbf{239.903} & \textbf{2.9844}$\times$ & \textbf{90.09} & \textbf{75.76} & \textbf{69.33} & \textbf{0.00} \\
\cmidrule(lr){2-10}
& \multirow{7}{*}{PointVector-L}
& FPS-CUDA (NeurIPS'17)~\cite{qi2017pointnetpp} & \exactref & 713.910 & 1.0000$\times$ & 90.97 & 76.75 & 70.83 & 0.00 \\
& & QuickFPS-GPU (TCAD'23)~\cite{han2023quickfps}$^{\dagger}$ & \exactno & 336.592 & 2.1210$\times$ & 90.92 & 76.65 & 70.74 & $-0.09$ \\
& & FlashFPS-p25 (DAC'26)~\cite{fu2026flashfps} & \exactno & 426.095 & 1.6755$\times$ & 90.93 & 76.74 & 70.79 & $-0.04$ \\
& & FlashFPS-p50 (DAC'26)~\cite{fu2026flashfps} & \exactno & 250.189 & 2.8535$\times$ & 90.84 & 76.56 & 70.55 & $-0.28$ \\
& & FlashFPS-p75 (DAC'26)~\cite{fu2026flashfps} & \exactno & \textbf{141.243} & \textbf{5.0545}$\times$ & 90.70 & 76.32 & 70.27 & $-0.56$ \\
\cmidrule(lr){3-10}
& & CertSkip-FPS (AAAI'27, accepted)~\cite{zhao2026certskip} & \exactyes & 398.732 & 1.7904$\times$ & 90.97 & 76.75 & 70.83 & 0.00 \\
& & \textbf{ResidentFPS (Ours)} & \exactyes & \textbf{237.248} & \textbf{3.0091}$\times$ & \textbf{90.97} & \textbf{76.75} & \textbf{70.83} & \textbf{0.00} \\
\midrule
\multirow{14}{*}{ScanNet}
& \multirow{7}{*}{PointNeXt-L}
& FPS-CUDA (NeurIPS'17)~\cite{qi2017pointnetpp} & \exactref & 1217.073 & 1.0000$\times$ & 89.03 & 78.54 & 70.33 & 0.00 \\
& & QuickFPS-GPU (TCAD'23)~\cite{han2023quickfps}$^{\dagger}$ & \exactno & 476.407 & 2.5547$\times$ & 89.02 & 78.54 & 70.33 & 0.00 \\
& & FlashFPS-p25 (DAC'26)~\cite{fu2026flashfps} & \exactno & 716.399 & 1.6989$\times$ & \textbf{89.09} & \textbf{78.58} & \textbf{70.42} & \textbf{$+0.09$} \\
& & FlashFPS-p50 (DAC'26)~\cite{fu2026flashfps} & \exactno & 409.943 & 2.9689$\times$ & 89.00 & 78.44 & 70.27 & $-0.06$ \\
& & FlashFPS-p75 (DAC'26)~\cite{fu2026flashfps} & \exactno & \textbf{222.005} & \textbf{5.4822}$\times$ & 88.85 & 78.19 & 69.94 & $-0.39$ \\
\cmidrule(lr){3-10}
& & CertSkip-FPS (AAAI'27, accepted)~\cite{zhao2026certskip} & \exactyes & 629.503 & 1.9334$\times$ & 89.03 & 78.54 & 70.33 & 0.00 \\
& & \textbf{ResidentFPS (Ours)} & \exactyes & \textbf{342.010} & \textbf{3.5586}$\times$ & 89.03 & 78.54 & 70.33 & 0.00 \\
\cmidrule(lr){2-10}
& \multirow{7}{*}{PointVector-L}
& FPS-CUDA (NeurIPS'17)~\cite{qi2017pointnetpp} & \exactref & 1202.684 & 1.0000$\times$ & 89.11 & 77.96 & 70.05 & 0.00 \\
& & QuickFPS-GPU (TCAD'23)~\cite{han2023quickfps}$^{\dagger}$ & \exactno & 475.844 & 2.5275$\times$ & 89.03 & 77.84 & 69.85 & $-0.20$ \\
& & FlashFPS-p25 (DAC'26)~\cite{fu2026flashfps} & \exactno & 709.170 & 1.6959$\times$ & 89.06 & 77.88 & 69.96 & $-0.09$ \\
& & FlashFPS-p50 (DAC'26)~\cite{fu2026flashfps} & \exactno & 406.445 & 2.9590$\times$ & 88.98 & 77.77 & 69.84 & $-0.21$ \\
& & FlashFPS-p75 (DAC'26)~\cite{fu2026flashfps} & \exactno & \textbf{220.743} & \textbf{5.4483}$\times$ & 88.84 & 77.34 & 69.43 & $-0.62$ \\
\cmidrule(lr){3-10}
& & CertSkip-FPS (AAAI'27, accepted)~\cite{zhao2026certskip} & \exactyes & 624.735 & 1.9251$\times$ & 89.11 & 77.96 & 70.05 & 0.00 \\
& & \textbf{ResidentFPS (Ours)} & \exactyes & \textbf{341.286} & \textbf{3.5240}$\times$ & \textbf{89.11} & \textbf{77.96} & \textbf{70.05} & \textbf{0.00} \\
\bottomrule
\end{tabularx}
\vspace{2pt}

\parbox{0.98\textwidth}{\scriptsize\raggedright Each RTX 2080 Ti timing workload uses nine frozen inputs, each evaluated in seven independent process trials. PointNeXt-L and PointVector-L use separate timing corpora, and workloads are reported separately. Latency averages 63 steady-state scene--trial CUDA-event medians. Speedup divides the paired FPS-CUDA median sum by the method sum. Accuracy covers 68 S3DIS Area-5 and 312 ScanNet validation clouds, combining the frozen RTX 4090 baseline matrix with ResidentFPS paired RTX 2080 Ti task evidence. Ordered-exact denotes position-wise sampled-index equality to FPS-CUDA. Bold speedups mark the fastest ordered-exact and approximate point estimates within each workload. $^{\dagger}$Three QuickFPS scene--trial rows triggered the predefined timing-stability flag. The original formal measurements are retained.}
\end{table*}

ResidentFPS is the fastest ordered-exact method in every evaluated workload and preserves the reference task accuracy with $\Delta$mIoU of 0.00 throughout. Its PointNeXt-L and PointVector-L forward speedups over FPS-CUDA are $2.9844\times$ and $3.0091\times$ on S3DIS, and $3.5586\times$ and $3.5240\times$ on ScanNet. Relative to CertSkip-FPS, the four forward speedups are $1.6959\times$, $1.6807\times$, $1.8406\times$, and $1.8305\times$. At the sampler level, the corresponding CUDA-event speedups over FPS-CUDA are $4.3647\times$, $4.4273\times$, $5.5527\times$, and $5.4921\times$. Supplementary Sec.~\ref{SM-app:per-workload-2080} reports the paired ResidentFPS sampler speedups over CertSkip-FPS and ordered-exact stage counts for each workload.

\subsubsection{Sampling Semantics and Additional Backbone Validation}

Table~\ref{tab:primary-gpu} also separates ordered-exact acceleration from operating points with different sampling semantics. On S3DIS/PointNeXt-L, FlashFPS-p50 and FlashFPS-p75 achieve forward speedups of $2.8530\times$ and $5.0464\times$. Supplementary Table~\ref{SM-tab:uncertainty-2080} provides the 95\% confidence intervals for the forward speedups of all seven methods and the paired ResidentFPS-to-CertSkip-FPS speedup. Additional RTX 4090 speed--quality and complete-task results appear in Supplementary Tables~\ref{SM-tab:pareto}, \ref{SM-tab:perdataset-external}, and~\ref{SM-tab:task-metrics}.

The full-Area-5 PointNet++-SSG evaluation extends the comparison to another backbone. ResidentFPS achieves full-forward speedups of $2.4403\times$ over FPS-CUDA and $1.2924\times$ over CertSkip-FPS and preserves all evaluated logits and final labels. Complete results are reported in Supplementary Table~\ref{SM-tab:pointnet2}.

\subsubsection{Routing and Timing Mechanisms}

The routing ablation records 360 paired stage decisions: 180 all-reference decisions, 150 shared ResidentFPS decisions, and 30 protected-threshold ResidentFPS decisions rejected by the analytical branch. The combined policy retains all 30 of these protected-threshold decisions. No recorded stage is admitted solely by the analytical branch.

An independent CUDA-event mechanism check uses one fixed RTX 4090 scene across four independent processes to examine the sampler-to-model timing relation. Timings are reported as medians across trials. FPS-CUDA spends $142.1654$ ms of a $167.3777$ ms forward pass in the sampler. ResidentFPS reduces the sampler median to $63.1936$ ms and the forward median to $88.4951$ ms. If $f=t_{\mathrm{samp},0}/t_{\mathrm{fwd},0}$ and $S_s=t_{\mathrm{samp},0}/t_{\mathrm{samp},R}$, Amdahl's relation~\cite{amdahl1967validity} predicts
\begin{equation}
S_{\mathrm{fwd}}^{\mathrm{pred}}=\frac{1}{(1-f)+f/S_s}.
\label{eq:amdahl}
\end{equation}
Across paired trials, the median sampler speedup is $2.2494\times$, and Eq.~\eqref{eq:amdahl} gives a median predicted forward speedup of $1.8931\times$. The median measured forward speedup is $1.8906\times$, with a median per-trial relative error of $0.18\%$. This agreement supports the sampler-to-model timing decomposition for the measured scene.

\subsection{Cross-GPU Portability and Task-Level Equality}

This section evaluates the fixed RTX 2080 Ti policy on the RTX 4090 and traces equality from individual sampling stages to complete segmentation outputs.

\subsubsection{Fixed-Policy Transfer to RTX 4090}

Table~\ref{tab:main} reports PointNeXt-L deployment on the RTX 4090 using the input tensors, checkpoint, routing policy, and model coefficients fixed in the RTX 2080 Ti study. No target-platform timing-based tuning, refitting, or recalibration is applied.

\begin{table*}[!t]
\caption{Fixed-policy deployment timing on the RTX 4090 and frozen complete-split task accuracy with PointNeXt-L.}
\label{tab:main}
\centering
\scriptsize
\setlength{\tabcolsep}{1.7pt}
\renewcommand{\arraystretch}{1.08}
\begin{tabularx}{\textwidth}{@{}
>{\raggedright\arraybackslash}p{0.06\textwidth}
>{\raggedright\arraybackslash}p{0.135\textwidth}
>{\centering\arraybackslash}p{0.09\textwidth}
>{\centering\arraybackslash}p{0.126\textwidth}
>{\centering\arraybackslash}p{0.103\textwidth}
>{\centering\arraybackslash}p{0.126\textwidth}
>{\centering\arraybackslash}p{0.103\textwidth}
>{\centering\arraybackslash}X
>{\centering\arraybackslash}X
>{\centering\arraybackslash}X@{}}
\toprule
Dataset & Method & Ordered-exact & Forward latency (ms) & Forward speedup & Sampler latency (ms) & Sampler speedup & OA (\%) & mAcc (\%) & mIoU (\%) \\
\midrule
\multirow{3}{*}{S3DIS}
& FPS-CUDA & \exactref & 472.939 & 1.0000$\times$ & 425.255 & 1.0000$\times$ & 90.09 & 75.76 & 69.33 \\
& CertSkip-FPS & \exactyes & 275.651 & 1.7157$\times$ & 228.016 & 1.8650$\times$ & 90.09 & 75.76 & 69.33 \\
& \textbf{ResidentFPS (Ours)} & \exactyes & \textbf{154.404} & \textbf{3.0630}$\times$ & \textbf{106.716} & \textbf{3.9849}$\times$ & 90.09 & 75.76 & 69.33 \\
\midrule
\multirow{3}{*}{ScanNet}
& FPS-CUDA & \exactref & 807.413 & 1.0000$\times$ & 736.636 & 1.0000$\times$ & 89.03 & 78.54 & 70.33 \\
& CertSkip-FPS & \exactyes & 424.106 & 1.9038$\times$ & 353.400 & 2.0844$\times$ & 89.03 & 78.54 & 70.33 \\
& \textbf{ResidentFPS (Ours)} & \exactyes & \textbf{214.176} & \textbf{3.7699}$\times$ & \textbf{143.451} & \textbf{5.1351}$\times$ & 89.03 & 78.54 & 70.33 \\
\bottomrule
\end{tabularx}
\vspace{2pt}

\parbox{0.98\textwidth}{\scriptsize\raggedright Each dataset uses nine frozen inputs and five independent process trials. Latencies are arithmetic means of 45 scene--trial CUDA-event medians. Sampler profiling separately times all FPS calls per forward. Speedups divide paired FPS-CUDA time sums by method sums per dataset. Ordered-exact means position-wise indices equal FPS-CUDA. Both accelerated methods match all 180 checked stages per dataset, including ResidentFPS fallbacks. Deployment tensors, checkpoints, policy, and coefficients remain frozen from the RTX 2080 Ti study. Accuracy follows the frozen complete-split convention in Table~\ref{tab:primary-gpu} for 68 S3DIS Area-5 and 312 ScanNet validation clouds. ResidentFPS task accuracy is evaluated directly on the RTX 4090 for both datasets.}
\end{table*}

Over FPS-CUDA, ResidentFPS achieves forward speedups of $3.0630\times$ on S3DIS and $3.7699\times$ on ScanNet. The corresponding sampler speedups are $3.9849\times$ and $5.1351\times$. Against CertSkip-FPS, the forward speedups are $1.7853\times$ and $1.9802\times$, and the sampler speedups are $2.1367\times$ and $2.4636\times$. ResidentFPS matches FPS-CUDA at all 180 checked stages in each dataset, including both resident and fallback routes. Every stage follows the routing decision of the fixed union policy. Across all 90 paired input--trial records, the union policy has the same measured PyTorch peak allocated memory as the protected-threshold branch. These results establish fixed-policy portability from the RTX 2080 Ti to the RTX 4090 across both evaluated workloads.

\subsubsection{Task-Level Equality on S3DIS}

The separate RTX 4090 evaluation on all 68 S3DIS Area-5 clouds verifies agreement in both ordered sampling indices and final segmentation outputs. CertSkip-FPS and ResidentFPS each match FPS-CUDA in all 16,192 sampling calls made during task evaluation. All three methods assign identical labels to all $78{,}589{,}348$ evaluated points and produce equal confusion matrices. Their OA, mAcc, and mIoU are therefore identical at $90.0855$, $75.7578$, and $69.3299$. Supplementary Table~\ref{SM-tab:task-metrics} reports the complete seven-method task record and prediction-change counts.

\subsubsection{Sampling-Semantics Visualization}

\begin{figure*}[!t]
  \centering
  \includegraphics[width=0.95\textwidth]{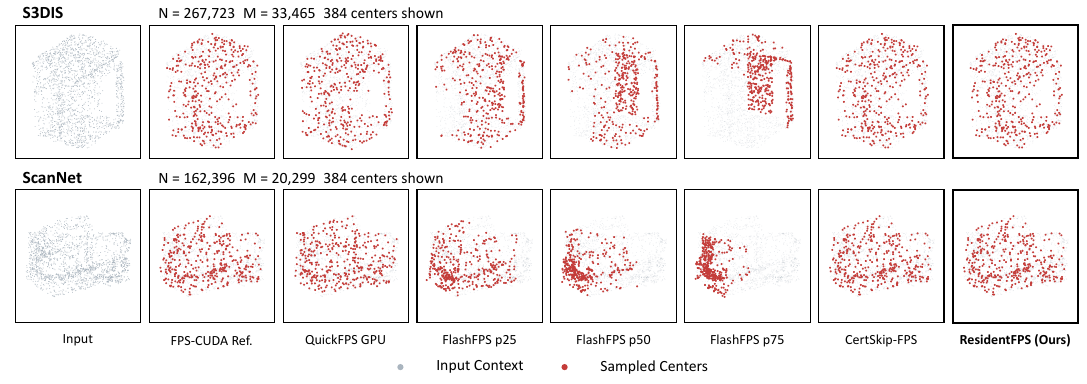}
  \caption{\textbf{Sampling patterns on full S3DIS and ScanNet point clouds.}
  Oblique orthographic views compare the evaluated methods on point clouds kept in source-file order, with $M=\lfloor N/8\rfloor$. Each row shares the same input and full sampling budget. Red points mark centers at the same 384 uniformly spaced output positions from each complete sequence against a shared grey input context. Each method retains its evaluated initialization and tie rules. Views and coordinate scales are shared within each row. Background points are subsampled only for display. Ordered-exact checks use the complete index sequences. Thicker frames identify ResidentFPS.}
  \label{fig:sampling-patterns}
\end{figure*}

\begin{figure*}[t]
  \centering
  \includegraphics[width=0.95\textwidth]{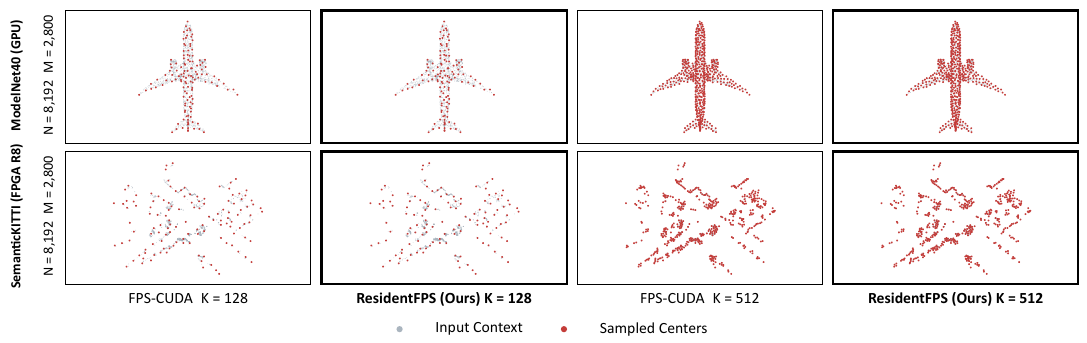}
  \caption{\textbf{Ordered FPS-CUDA and ResidentFPS prefixes on frozen operator inputs.}
  Paired prefixes at $K=128$ and $512$ are extracted from complete calls with $N=8192$ and $M=2800$. ModelNet40 uses GPU ResidentFPS, and SemanticKITTI uses FPGA R8. Grey points provide input context, and red points mark prefix centers. Views and coordinate scales are shared within each row. Background points are subsampled only for display. Ordered-exact checks use the complete index sequences. ModelNet40 and SemanticKITTI provide operator-level examples. Thicker frames identify ResidentFPS.}
  \label{fig:ordered-prefixes}
\end{figure*}

Figure~\ref{fig:sampling-patterns} compares full-cloud sampling patterns on S3DIS and ScanNet under shared views and sampling budgets. FlashFPS changes the regional distribution of selected centers. On the RTX 2080 Ti, ResidentFPS and CertSkip-FPS match the complete FPS-CUDA sequences for both visualized inputs. QuickFPS-GPU produces a different sequence under its alternative-tie semantics. Figure~\ref{fig:ordered-prefixes} then presents paired FPS-CUDA and ResidentFPS prefixes on frozen operator inputs, using GPU ResidentFPS for ModelNet40 D0~\cite{wu20153dshapenets} and FPGA R8 for SemanticKITTI D1~\cite{behley2019semantickitti}. The displayed prefixes come from complete sequences verified under their corresponding ordered-exact protocols.

\input{fpga_results}

\subsection{Discussion and Limitations}

\paragraph{Exactness and operating points.}
Ordered exactness preserves center identity and order for downstream grouping and supports pretrained-checkpoint deployment under the reference numerical contract. Approximate samplers provide complementary speed--quality operating points, as shown in Table~\ref{tab:primary-gpu}.

\paragraph{Supported domain and routing.}
The current GPU kernel supports float32, batch size one, and the evaluated $T=256,I=4$ configuration, and it retains $O(NM)$ work. Four transferred RTX 4090 boundary cases admitted by the protected threshold have a median ResidentFPS/reference speedup of $0.7332\times$. The reported gains are workload-level results, and the dispatcher routes oversized or rejected calls to the exact reference operator. Larger batches, other data types, or other budgets require separate capacity and correctness validation.

\paragraph{FPGA evidence and measurement scope.}
The synthesized core covers batch one, finite FP32 inputs, $N\leq8192$, and $M\leq2800$. Host C++ regression covers the six base variants. RTL co-simulation covers the H1 and R8 endpoints. PR8 has a separate physical-board campaign and post-route implementation. The physical matrices use two frozen operator vectors. H0, H1, and PR8 are internal controls, and the Cortex-A53 result is a single-threaded same-SoC reference. PS \texttt{XTime} measures accelerator and end-to-end board-call intervals. Invocation cycles are differences between two PL counter snapshots, and the APM measures HP0 bytes. Firmware reports the 99.99-MHz clock frequency. Each row of implementation results comes from one post-route run, and every ResidentFPS power value is a Vivado vectorless estimate. Board power and energy per invocation were not measured.

\paragraph{Cross-architecture interpretation.}
Across both architectures, resident state and deterministic hierarchical reduction accelerate the exhaustive recurrence while preserving the ordered sequence. CUDA events quantify GPU network and sampler execution. PS timers, PL counter snapshots, the phase-marker timer, and the APM quantify FPGA board-call latency, PL invocation cycles, phase intervals, and physical data movement. GPU and FPGA results are evaluated within their respective native timing boundaries.

\section{Conclusion}

\method{} accelerates the complete FP32 FPS recurrence while preserving the evaluated reference order. Its cross-architecture principle keeps coordinates and nearest-distance state resident across rounds, parallelizes exhaustive scans, and uses the same total-order comparator throughout hierarchical reduction. On GPUs, capacity-aware cooperative execution with exact reference fallback delivers $2.984\times$--$3.559\times$ full-forward speedups across four S3DIS and ScanNet workloads on the RTX 2080 Ti while retaining reference task accuracy. The frozen PointNeXt-L policy transfers to the RTX 4090 without retiming or refitting, reaching $3.063\times$ and $3.770\times$ on the two datasets. On the FPGA, cyclic banks feed pipelined FP32 processing elements. Board validation across six base FPGA configurations confirms that all ordered sequences exactly match FPS-CUDA. At $N=8{,}192$ and $M=2{,}800$, full residency achieves a $48.261\times$ PS-timed end-to-end speedup and a $4{,}189\times$ reduction in measured HP0 traffic relative to the matched eight-PE external-state endpoint. At the same PE count, post-route R8 uses 26.08\% fewer CLB LUTs and 35.67\% fewer registers than H1, with 16 additional BRAM tiles. Resident exhaustive execution thus enables ordered-exact acceleration on the evaluated platforms.

\vspace{-8pt}
\section*{Acknowledgment}

We used GPT to polish the language of this paper. All AI-assisted revisions were carefully reviewed by the authors.

%% file: fpga_results.tex
\subsection{FPGA Functional Verification}
\label{sec:fpga-results}

FPGA validation confirms ordered-index agreement in host C++ regression, C/RTL co-simulation, and physical-board runs. All 258 executions of the common 43-case host C++ regression match over 24,084 ordered positions across the six base variants. Directed C/RTL co-simulation further validates H1 and R8, the external-state and fully resident configurations, over six cases and 109 ordered positions per design.
The six-configuration board matrix covers 240 configuration--input--shape groups and 29,480 complete FPS invocations. Firmware compares every complete index sequence against the FPS-CUDA reference sequence (E0). All 31,560,320 ordered positions match. The accompanying audit of the six base configurations records 43/43 valid cold boots and 280,812/280,812 strict checks. The full-call C0 reference used in Table~\ref{tab:fpga-main} follows a separate three-boot campaign with 600 formal calls, and all 1,680,000 ordered output positions match the FPS-CUDA reference sequence (E0).

PR8 is the coordinate-resident configuration in the fixed-eight-PE ablation and is validated in a separate campaign. In its 43 host cases, all 4,014 ordered positions match the reference. Six directed C/RTL cases match 109 ordered positions across ten completed RTL transactions, including the invalid-shape checks. Three pilot and five formal board boots pass. The five formal canonical logs contain 7,815 complete \texttt{PL\_RUN PASS} records, including 6,700 formal performance records. Supplementary Table~\ref{SM-tab:fpga-protocol} details the separate campaign accounting and the predefined completeness rule. These results establish ordered-output correctness before the board-performance and mechanism comparisons below.

\subsection{FPGA Board Results}

\subsubsection{Same-SoC FPS performance}

At the main workload $(N,M)=(8192,2800)$, each implementation executes the same complete FP32 recurrence,
\[
8192(2800-1)=22{,}929{,}408
\]
point updates, and returns 2,800 ordered indices. Table~\ref{tab:fpga-main} compares the single-threaded Cortex-A53 reference C0 with ResidentFPS-R8 on the frozen ModelNet40 and SemanticKITTI operator inputs under this common FP32/E0 contract.
\begin{table*}[!t]
\caption{Same-SoC comparison of the FPS reference and ResidentFPS-R8 at $N=8192$ and $M=2800$.}
\label{tab:fpga-main}
\centering
\scriptsize
\setlength{\tabcolsep}{3.5pt}
\renewcommand{\arraystretch}{1.08}
\begin{tabularx}{\textwidth}{@{}
>{\centering\arraybackslash}p{0.12\textwidth}
>{\raggedright\arraybackslash}p{0.15\textwidth}
>{\raggedright\arraybackslash}p{0.19\textwidth}
>{\raggedright\arraybackslash}p{0.155\textwidth}
>{\centering\arraybackslash}p{0.095\textwidth}
>{\centering\arraybackslash}p{0.118\textwidth}
>{\centering\arraybackslash}X@{}}
\toprule
Input source & Input & Method & Execution & Ordered-exact & Call latency (ms) $\downarrow$ & Speedup $\uparrow$ \\
\midrule
\multirow{2}{*}{ModelNet40} & \multirow{2}{=}{Airplane surface (D0)}
& FPS reference (C0) & Cortex-A53, 1 thread & \exactref & 1,492.8300 & 1.0000$\times$ \\
& & \textbf{ResidentFPS-R8 (Ours)} & FPGA, 8 PEs & \exactyes & \textbf{31.434} & \textbf{47.4909}$\times$ \\
\midrule
\multirow{2}{*}{SemanticKITTI} & \multirow{2}{=}{LiDAR points (D1)}
& FPS reference (C0) & Cortex-A53, 1 thread & \exactref & 1,492.7225 & 1.0000$\times$ \\
& & \textbf{ResidentFPS-R8 (Ours)} & FPGA, 8 PEs & \exactyes & \textbf{31.434} & \textbf{47.4875}$\times$ \\
\bottomrule
\end{tabularx}
\vspace{2pt}

\parbox{0.985\textwidth}{\footnotesize\raggedright D0 and D1 are frozen operator inputs evaluated by both implementations under the exhaustive FP32/E0 contract. Call latency is the PS end-to-end full-call interval and is reported as the median of per-boot formal medians over three C0 cold boots and five R8 cold boots. Speedup is relative to C0 within each input group.}
\end{table*}
ResidentFPS-R8 completes both inputs in 31.434 ms and remains ordered-exact. On D0, it reduces call latency from 1,492.8300 to 31.434 ms and achieves a $47.4909\times$ speedup over C0. On D1, it reduces call latency from 1,492.7225 to 31.434 ms and achieves a $47.4875\times$ speedup.

\subsubsection{State residency and PE scaling}

Table~\ref{tab:fpga-ablation} separates the effects of state placement and PE count. H1, PR8, and R8 hold the PE count at eight and vary the on-chip residency of coordinates and nearest-distance state, with H1 and PR8 serving as internal controls. R1, R2, R4, and R8 retain both arrays in cyclic on-chip banks while scaling the PE count.
\begin{table*}[!t]
\caption{Physical-board ablation of state residency and PE count on the ModelNet40 airplane input at $N=8192$ and $M=2800$.}
\label{tab:fpga-ablation}
\centering
\scriptsize
\setlength{\tabcolsep}{3pt}
\renewcommand{\arraystretch}{1.08}
\begin{tabularx}{\textwidth}{@{}
>{\raggedright\arraybackslash}p{0.21\textwidth}
>{\centering\arraybackslash}p{0.025\textwidth}
>{\raggedright\arraybackslash}p{0.185\textwidth}
>{\centering\arraybackslash}p{0.085\textwidth}
>{\centering\arraybackslash}p{0.115\textwidth}
>{\centering\arraybackslash}p{0.105\textwidth}
>{\centering\arraybackslash}p{0.115\textwidth}
>{\centering\arraybackslash}X@{}}
\toprule
Configuration & PEs & On-chip state & Ordered-exact & HP0 total (bytes) $\downarrow$ & PL cycles $\downarrow$ & Call latency (ms) $\downarrow$ & Speedup $\uparrow$ \\
\midrule
FPS with external state (H1) & 8 & None & \exactyes & 458,730,432 & 151,686,169.5 & 1,517.0405 & 1.0000$\times$ \\
FPS with resident coordinates (PR8) & 8 & Coordinates & \exactyes & 183,577,536 & 79,575,132 & 795.858 & 1.9062$\times$ \\
\midrule
ResidentFPS-R1 & 1 & Coordinates + nearest distances & \exactyes & 109,504 & 23,046,832 & 230.519 & 6.5810$\times$ \\
ResidentFPS-R2 & 2 & Coordinates + nearest distances & \exactyes & 109,504 & 11,604,532 & 116.084 & 13.0685$\times$ \\
ResidentFPS-R4 & 4 & Coordinates + nearest distances & \exactyes & 109,504 & 5,916,957 & 59.203 & 25.6244$\times$ \\
\textbf{ResidentFPS-R8 (Ours)} & 8 & Coordinates + nearest distances & \exactyes & 109,504 & \textbf{3,140,357} & \textbf{31.434} & \textbf{48.2611}$\times$ \\
\bottomrule
\end{tabularx}
\vspace{2pt}

\parbox{0.985\textwidth}{\footnotesize\raggedright Ordered-exact denotes position-wise agreement with the frozen CUDA E0 sequence. Call latency is the PS end-to-end interval. PL cycles are differences between free-running counter snapshots bracketing each invocation. Both use medians of per-boot formal medians, with three cold boots for R1/R2/R4 and five for H1/PR8/R8. The 0.5-cycle fraction arises from averaging the two central integer counts when computing a per-boot median. Speedup is $T_{\mathrm{H1}}/T_{\mathrm{config}}$ using call latencies. On-chip state covers coordinates and nearest distances, with None placing both in external DDR. HP0 total sums measured APM read and write bytes.}
\end{table*}
At eight PEs, coordinate residency reduces the D0 call latency from 1,517.0405 ms (H1) to 795.858 ms (PR8), giving a $1.906170\times$ speedup. Retaining the nearest-distance state as well reduces latency to 31.434 ms, giving a $25.318381\times$ speedup over PR8 and a $48.2611\times$ speedup over H1. Measured as shares of the absolute H1-to-R8 latency decrease, the coordinate-residency and nearest-distance-residency steps contribute 48.5447\% and 51.4553\%, respectively.

At $(N,M)=(8192,2800)$ on D1, PR8 and R8 have the same displayed call latencies and HP0 totals as on D0. H1 takes 1,517.041 ms. The ordering at a fixed PE count holds across both frozen inputs and all 20 legal shapes. End-to-end latency and PL invocation cycles satisfy \mbox{H1 $>$ PR8 $>$ R8} in all 40 matched input--shape groups, using 20,100 formal performance records and aggregating each result as the median of five per-boot medians. The H1/PR8 speedup ranges from $1.880860\times$ to $1.906170\times$, and the PR8/R8 speedup ranges from $14.396285\times$ to $25.318381\times$.

Within the fully resident family, R2, R4, and R8 achieve end-to-end speedups of $1.9858\times$, $3.8937\times$, and $7.3334\times$ over R1, with parallel efficiencies of 99.29\%, 97.34\%, and 91.67\%, respectively. R8 is the fastest of the six base configurations in all 40 matched groups. Its speedup over R1 ranges from $4.3034\times$ to $7.3334\times$, with a median of $6.1642\times$.
The matched one-PE control separates banking from parallel scaling. H0 and R1 take 230.239 and 230.519 ms, respectively, showing that cyclic banking alone does not reduce latency. The R2, R4, and R8 results show its benefit when the banks supply additional PEs.

\subsubsection{Traffic and phase evidence}

The HP0 and phase measurements explain the measured latency hierarchy. At the main D0 workload, measured HP0 traffic decreases from 458,730,432 bytes for H1 to 183,577,536 bytes for PR8 and 109,504 bytes for R8. The corresponding H1/PR8, PR8/R8, and H1/R8 traffic ratios are $2.49884\times$, $1{,}676.44594\times$, and $4{,}189.166\times$.

The phase-marker timer reports load, compute, and store intervals. The compute interval includes output writeback, while the store interval covers the final control cycles at writeback completion. H1 and PR8 share a 33,121-cycle load phase and a two-cycle store phase, while their median compute phases decrease from 151,652,896.5 to 79,541,858 cycles. R8 uses 24,613 load cycles, 3,115,587 compute cycles, and one store cycle.
Retaining coordinates on chip removes repeated external coordinate transfers. Retaining nearest-distance state on chip as well removes its per-round external transfers. The remaining difference between traffic and latency ratios reflects burst behavior, transaction overhead, arithmetic, pipeline drain, and fixed control costs.

\subsubsection{Post-route timing and resources}

All seven full-system implementations meet the common 10-ns target, contain no failed or unrouted nets, and report zero DRC errors before bitstream generation. Table~\ref{tab:fpga-pe8-resources} compares the fixed-eight-PE residency group.
\begin{table}[!t]
\caption{Post-route timing and resource utilization for the fixed-eight-PE residency group under the common 10-ns target.}
\label{tab:fpga-pe8-resources}
\centering
\footnotesize
\setlength{\tabcolsep}{2.5pt}
\renewcommand{\arraystretch}{1.08}
\begin{tabularx}{\columnwidth}{@{}
>{\raggedright\arraybackslash}p{0.230\columnwidth}
>{\centering\arraybackslash}p{0.245\columnwidth}
>{\centering\arraybackslash}p{0.237\columnwidth}
>{\centering\arraybackslash}X@{}}
\toprule
Metric & FPS with external state (H1) & FPS with resident coordinates (PR8) & \textbf{ResidentFPS-R8 (Ours)} \\
\midrule
PEs & 8 & 8 & 8 \\
On-chip state & None & Coordinates & Coordinates + nearest distances \\
WNS (ns) & 2.254 & 1.876 & 2.957 \\
CLB LUTs & 38,170 & 38,067 & 28,215 \\
Registers & 57,230 & 56,980 & 36,817 \\
BRAM (KiB) & 130.5 (9.29\%) & 184.5 (13.14\%) & 202.5 (14.42\%) \\
DSPs & 155 & 154 & 154 \\
\bottomrule
\end{tabularx}
\vspace{2pt}

\parbox{0.98\columnwidth}{\footnotesize\raggedright H1 and PR8 are author-constructed internal controls. Each configuration represents one full-system post-route implementation run under the common 10-ns target. Positive WNS denotes timing closure. BRAM reports allocated nominal capacity in KiB, with device utilization in parentheses. One 36-Kb tile equals 4.5 KiB. Supplementary Table~\ref{SM-tab:fpga-ppa} reports all seven implementations.}
\end{table}
At eight PEs, R8 uses 26.08\% fewer CLB LUTs and 35.67\% fewer registers than H1, with 72 KiB of additional BRAM capacity. Relative to PR8, it uses 25.88\% fewer CLB LUTs and 35.39\% fewer registers with 18 KiB of additional BRAM capacity. R8 uses 154 DSPs and closes timing with 2.957-ns WNS.

The comparison at eight PEs links state placement to lower external traffic and PS end-to-end call latency. The fully resident configurations show how cyclic banks support PE scaling. At the main D0 workload, R8 achieves a $48.2611\times$ PS end-to-end speedup and a $4{,}189.166\times$ reduction in measured HP0 traffic relative to H1. Within the resident family, scaling from R1 to R8 reaches $7.3334\times$ and preserves the complete ordered output.

\input{external_hardware_comparison}

%% file: external_hardware_comparison.tex
\subsection{Positioning among FPS Implementations}

\method{} accelerates the complete FP32 recurrence through resident state and deterministic hierarchical reduction on GPUs and FPGAs while preserving ordered-exact output under the evaluated contract. The GPU realization combines cooperative scans with capacity admission and exact fallback, and the FPGA realization uses cyclic on-chip banks and pipelined FP32 PEs. Tables~\ref{tab:primary-gpu} and~\ref{tab:main} quantify GPU model-level gains and fixed-policy transfer. Tables~\ref{tab:fpga-main} and~\ref{tab:fpga-ablation} quantify FPGA same-SoC performance, state-residency gains, and PE scaling. Supplementary Tables~\ref{SM-tab:fps-positioning}, \ref{SM-tab:external-fps-performance}, and~\ref{SM-tab:external-fps-cost} compare representative FPS implementations by acceleration strategy, sampling semantics, platform, validation evidence, performance on each implementation's reported workload, and implementation cost.

%% file: references_main.tex

%% file: supplementary_body.tex
\section{Implementation and Evaluation Details}
\label{SM-sec:supp-implementation}

For readability, numerical results are rounded to the displayed precision, with additional decimal places retained for detailed comparisons. Speedups are computed from unrounded timing statistics using the aggregation protocol specified for each experiment.

\subsection{Reference tie encoding}
\label{SM-app:tie}

For the evaluated reference kernel, the source-level rank used on equal distances is
\begin{align}
q&=\min\!\left(1024,2^{\lfloor\log_2N\rfloor}\right),\\
\rho_{\mathrm{ref}}(i)&=\bigl(\operatorname{bitrev}_{\log_2q}
(i\bmod q),i\bigr),
\end{align}
ordered lexicographically. At the thread, block, and grid levels, the resident comparator applies the same rank. This rank defines the evaluated reference reduction tree. Other FPS libraries may use different equal-distance ordering.

\subsection{Cross-GPU protocol counts}

The primary RTX 2080 Ti timing matrix contains two backbones, two datasets, seven methods, and seven trials. Each of the four workloads contains 63 paired scene--trial units and 441 method rows. Across the matrix, ResidentFPS matches the reference in 1,008 of 1,008 stage checks. The archived RTX 4090 deployment uses PointNeXt-L, five trials, and 45 scene--trial units per dataset. ResidentFPS matches the reference in 180 of 180 stage checks on S3DIS and 180 of 180 on ScanNet. The RTX 4090 extensions are compiled natively for sm89.

\subsection{Full-task semantic checks}

The RTX 4090 full-task study evaluates the reference, CertSkip-FPS, ResidentFPS, FlashFPS-p25, FlashFPS-p50, FlashFPS-p75, and QuickFPS on all 68 S3DIS Area-5 clouds. Baseline task values come from the archive shared with CertSkip-FPS, and this study adds ResidentFPS with position-wise equality checks. For every method, two rounds reproduce identical aggregate predictions and confusion matrices. In this study, the ordered-exact methods also match the reference final predictions point by point. Approximate methods are evaluated under their defined semantics, and their differences from the reference are included in the task metrics.

\subsection{RTX 2080 Ti targeted task closure}

The targeted RTX 2080 Ti study measures same-process closure on two historical anomaly scenes. Across 110 paired forwards, each method executes 440 sampling-stage calls. All $84{,}053{,}658$ pre-merge logits match bitwise, and all $1{,}718{,}517$ final labels are preserved. Repeated execution of the downstream GPU scatter changes 335 and 343 of the $22{,}340{,}721$ elements for the reference and ResidentFPS, respectively, with maximum absolute differences of $4.768\times10^{-7}$ and $7.15\times10^{-7}$. Both methods produce zero mismatches under allclose, argmax, and final-label comparisons. The supported scope is conditional same-process closure on these two scenes. Independent full-split bitwise identity lies outside this experiment.

\subsection{Routing-boundary observations}

Four resident cases near the transferred $M=2800$ threshold reach a median local speedup of $0.7332\times$ on the RTX 4090, and the RTX 2080 Ti study includes cold invocations below parity. The frozen router depends on shape rather than target-platform timing, and its threshold remains unchanged. These observations bound the performance claim to the evaluated workloads. The exact fallback remains part of the frozen routing contract, and individual feasible shapes may fall below parity.

\input{appendix_tables}


\subsection{CertSkip-FPS and Evaluation Provenance}

CertSkip-FPS~\cite{SM-zhao2026certskip} reduces computation through certified update skipping over Morton leaves and AABBs, using fused-flat and witness paths. ResidentFPS performs exhaustive updates, keeps coordinate and nearest-distance tiles resident, and executes a cooperative loop with exact-reference fallback. Its mechanism uses no candidate reuse.

\newpage
The two works share the reference contract, parts of the evaluation infrastructure, datasets, checkpoints, and baseline task results. The new evidence in this paper comprises resident GPU execution, cross-GPU transfer, ResidentFPS-specific external-sampler timing, mechanism analysis, and the FPGA realization.

\section{Additional Numerical Results}
\label{SM-sec:supp-numerical}

\subsection{Main-Platform RTX 2080 Ti Timing Uncertainty}

Table~\ref{SM-tab:uncertainty-2080} reports S3DIS/PointNeXt-L forward-speedup confidence intervals for the comparison in Table~\ref{tab:primary-gpu} of the main manuscript.

\begin{table}[!t]
\caption{Bootstrap uncertainty for S3DIS/PointNeXt-L model-forward speedups on the RTX 2080 Ti relative to FPS-CUDA.}
\label{SM-tab:uncertainty-2080}
\centering
\small
\setlength{\tabcolsep}{3pt}
\renewcommand{\arraystretch}{1.15}
\newcommand{\uncertaintycell}[2]{#1 & #2}
\begin{tabular*}{\columnwidth}{@{\extracolsep{\fill}}lcc@{}}
\toprule
Method & \uncertaintycell{Forward speedup}{[95\% CI]} \\
\midrule
FPS-CUDA & \uncertaintycell{1.0000$\times$}{[1.0000, 1.0000]} \\
QuickFPS-GPU & \uncertaintycell{2.0994$\times$}{[1.4181, 2.6362]} \\
FlashFPS-p25 & \uncertaintycell{1.6795$\times$}{[1.6195, 1.7087]} \\
FlashFPS-p50 & \uncertaintycell{2.8530$\times$}{[2.5879, 2.9833]} \\
FlashFPS-p75 & \uncertaintycell{\textbf{5.0464}$\times$}{[4.1363, 5.5720]} \\
CertSkip-FPS & \uncertaintycell{1.7597$\times$}{[1.4139, 1.9319]} \\
\textbf{ResidentFPS (Ours)} & \uncertaintycell{\textbf{2.9844}$\times$}{[2.1218, 3.6070]} \\
\bottomrule
\end{tabular*}
\vspace{2pt}

\parbox{\columnwidth}{\scriptsize\raggedright Timing uses nine frozen inputs and seven process trials per input. The 10,000-draw paired bootstrap resamples inputs while retaining all their trials. Timing runs use the frozen checkpoint and corresponding sampler configurations. The paired ResidentFPS/CertSkip-FPS forward speedup is 1.6959$\times$ [1.4967, 1.8812]. Bold numbers mark the fastest ordered-exact and approximate speedups.}
\end{table}
\subsection{Archived RTX 4090 Speed--Quality Results}

Table~\ref{SM-tab:pareto} reports the independent archived RTX 4090 S3DIS speed--quality study. Timing uses nine frozen inputs with five process trials per input, while task quality uses the complete 68-cloud archive under the same fixed configurations. Under this protocol, \method{} reaches $3.0593\times$ over Reference FPS, with a scene-cluster 95\% CI of $[2.0857,3.8054]$. It is $1.7832\times$ faster than CertSkip-FPS, with a CI of $[1.5324,2.0169]$.
ResidentFPS preserves every paired ordered output in the timing study and every final point label in the task study. This archive is separate from the five-trial K2 deployment result in Table~\ref{tab:main} of the main manuscript.
\newpage
\null\newpage
\null\newpage

\begin{table*}[!b]
\caption{Bootstrap uncertainty for the S3DIS speed--quality comparison on the RTX 4090 relative to Reference FPS.}
\label{SM-tab:pareto}
\centering
\scriptsize
\begin{tabular*}{0.74\textwidth}{@{\extracolsep{\fill}}lccc@{}}
\toprule
Method & Semantics & Forward/reference & $\Delta$mIoU (pp) \\
\midrule
Reference FPS (baseline) & Ordered exact & $1.000\,[1.000,1.000]$ & $0.000\,[0,0]$ \\
CertSkip-FPS (baseline) & Ordered exact & $1.716\,[1.361,1.896]$ & $0.000\,[0,0]$ \\
\textbf{\method{} (Ours)} & Ordered exact & $\mathbf{3.059\,[2.086,3.805]}$ & $0.000\,[0,0]$ \\
\midrule
QuickFPS$^\dagger$ & Alternative tie & $1.652\,[1.061,2.132]$ & $-0.029\,[-0.131,0.043]$ \\
\midrule
FlashFPS-p50 & Approximate & $3.069\,[2.776,3.213]$ & $-0.200\,[-0.358,-0.073]$ \\
FlashFPS-p75 & Approximate & $\mathbf{5.979\,[4.804,6.692]}$ & $-0.318\,[-0.508,-0.125]$ \\
\bottomrule
\end{tabular*}
\vspace{2pt}

\parbox{0.98\textwidth}{\footnotesize Reference FPS and CertSkip-FPS are ordered-exact baselines. Timing uses nine frozen inputs with five process trials per input, while task quality uses the fixed 68-cloud evaluation. Timing and task quality are separate evaluations connected by fixed method configurations. Intervals are 95\% scene- or cloud-cluster bootstrap CIs. Non-ResidentFPS quality values reuse the shared task archive. Bold speedups mark the fastest ordered-exact and approximate entries, respectively. $^\dagger$QuickFPS timing is provisional because it did not pass the predefined stability criterion.}
\end{table*}

In this RTX 4090 archive, FlashFPS-p25 provides a complete task-quality estimate and has no matched nine-scene timing result. FlashFPS-p50 reaches $3.0689\times$ with mIoU lower by $0.2003$ percentage points. FlashFPS-p75 reaches $5.9790\times$ with a $\Delta$mIoU of $-0.3185$ points. Both mIoU intervals exclude zero. QuickFPS's mIoU interval crosses zero. Its timing is provisional because ten process cells exceeded the 3\% robust-CV threshold and four remained above it after the pre-registered confirmation. The original measurements and confirmation runs are reported separately.

\subsection{Per-dataset external timing}
\label{SM-app:perdataset}

Table~\ref{SM-tab:perdataset-external} reports the archived RTX 4090 external-sampler timing separately for S3DIS and ScanNet. The S3DIS rows provide the timing component of Table~\ref{SM-tab:pareto}. Timing samples remain separate by dataset. QuickFPS retains its original provisional point estimates, and the confirmation runs remain separate.

\begin{table*}[!t]
\caption{Per-dataset RTX 4090 forward speedups in the external-sampler archive.}
\label{SM-tab:perdataset-external}
\centering
\scriptsize
\begin{tabular*}{0.74\textwidth}{@{\extracolsep{\fill}}lccc@{}}
\toprule
Method & Semantics & S3DIS speedup [95\% CI] & ScanNet speedup [95\% CI] \\
\midrule
Reference FPS (baseline) & Ordered exact & 1.0000 [1.0000, 1.0000] & 1.0000 [1.0000, 1.0000] \\
CertSkip-FPS (baseline) & Ordered exact & 1.7156 [1.3608, 1.8963] & 1.9035 [1.6574, 2.0624] \\
\textbf{ResidentFPS (Ours)} & Ordered exact & \textbf{3.0593 [2.0857, 3.8054]} & \textbf{3.7641 [2.8609, 4.3921]} \\
\midrule
QuickFPS$^\dagger$ & Alternative tie & 1.6521 [1.0612, 2.1319] & 2.0890 [1.5064, 2.5308] \\
\midrule
FlashFPS-p50 & Approximate & 3.0689 [2.7764, 3.2127] & 3.2096 [3.0187, 3.3039] \\
FlashFPS-p75 & Approximate & \textbf{5.9790 [4.8045, 6.6919]} & \textbf{6.5657 [5.6763, 7.0681]} \\
\bottomrule
\end{tabular*}
\vspace{2pt}

\parbox{0.98\textwidth}{\footnotesize Each speedup uses the Reference FPS numerator from the same dataset. Intervals are 95\% scene-cluster bootstrap CIs. Bold entries mark the fastest ordered-exact and approximate methods, respectively. FlashFPS-p25 has no formal matched timing in this archived RTX 4090 study. $^\dagger$QuickFPS timing is provisional and did not pass the predefined stability criterion.}
\end{table*}

\subsection{Per-Workload RTX 2080 Ti Paired Breakdown}
\label{SM-app:per-workload-2080}

For PointNeXt-L and PointVector-L, the paired ResidentFPS sampler speedups over CertSkip-FPS are $2.1830\times$ and $2.1623\times$ on S3DIS. The corresponding ScanNet values are $2.4980\times$ and $2.4797\times$. Each ratio is computed separately within one backbone--dataset workload using nine frozen inputs and seven independent process trials per input. ResidentFPS matches the reference at 252/252 ordered sampling stages in each workload.

\begin{table*}[!t]
\caption{S3DIS Area-5 task metrics on the RTX 4090. Reference FPS is the task baseline.}
\label{SM-tab:task-metrics}
\centering
\scriptsize
\begin{tabular*}{0.74\textwidth}{@{\extracolsep{\fill}}lccccc@{}}
\toprule
Method & Semantics & OA & mAcc & mIoU & Changed predictions \\
\midrule
Reference FPS (baseline) & Ordered exact & 90.0855 & 75.7578 & 69.3299 & 0 \\
CertSkip-FPS & Ordered exact & 90.0855 & 75.7578 & 69.3299 & 0 \\
\textbf{ResidentFPS (Ours)} & Ordered exact & 90.0855 & 75.7578 & 69.3299 & 0 \\
\midrule
QuickFPS & Alternative tie & 90.0805 & 75.7642 & 69.3009 & 1,627,915 \\
\midrule
FlashFPS-p25 & Approximate & 90.0528 & 75.7025 & 69.2060 & 1,683,574 \\
FlashFPS-p50 & Approximate & 89.9988 & 75.5972 & 69.1296 & 1,884,350 \\
FlashFPS-p75 & Approximate & 89.9196 & 75.4765 & 69.0115 & 2,191,879 \\
\bottomrule
\end{tabular*}
\vspace{2pt}

\parbox{0.98\textwidth}{\footnotesize Reference FPS, CertSkip-FPS, and ResidentFPS produce identical predictions. Prediction changes are measured against Reference FPS. Reference FPS, CertSkip-FPS, QuickFPS, and FlashFPS values come from the task archive shared with CertSkip-FPS. This study adds the ResidentFPS equality evaluation. Timing claims use separate formal timing studies.}
\end{table*}

\subsection{RTX 2080 Ti Peak-Memory Results}
\label{SM-app:peak-memory-2080}

Table~\ref{SM-tab:peak-memory-2080} reports peak allocated memory for complete model forwards in the four primary RTX 2080 Ti workloads. Across all 252 matched input--trial pairs, \method{} matches FPS-CUDA's measured peak allocated memory.

\begin{table*}[!t]
\caption{Peak allocated GPU memory for matched FPS-CUDA and ResidentFPS model forwards on the RTX 2080 Ti.}
\label{SM-tab:peak-memory-2080}
\centering
\footnotesize
\setlength{\tabcolsep}{4pt}
\renewcommand{\arraystretch}{1.10}
\begin{tabular*}{\textwidth}{@{\extracolsep{\fill}}lcccc@{}}
\toprule
Dataset & Backbone
& FPS-CUDA peak allocated (MiB)
& ResidentFPS peak allocated (MiB)
& Paired difference range (MiB) \\
\midrule
S3DIS  & PointNeXt-L    & 1182.398 & 1182.398 & [0.000, 0.000] \\
S3DIS  & PointVector-L  & 1021.762 & 1021.762 & [0.000, 0.000] \\
ScanNet & PointNeXt-L   & 1332.115 & 1332.115 & [0.000, 0.000] \\
ScanNet & PointVector-L & 1075.772 & 1075.772 & [0.000, 0.000] \\
\bottomrule
\end{tabular*}
\vspace{2pt}

\parbox{0.94\textwidth}{\footnotesize Each workload contains nine frozen source inputs and seven independent process trials, yielding 63 matched records. For each method and workload, the absolute entry is the largest \texttt{torch.cuda.max\_memory\_allocated()} value across the 63 complete model forwards. The paired difference is ResidentFPS minus FPS-CUDA for the same frozen input and process trial and is computed from byte counts before conversion. MiB denotes $2^{20}$ bytes. Incremental peak allocated memory and peak reserved memory also match in every pair.}
\end{table*}

%% file: appendix_tables.tex
\subsection{Additional Validation and Hardware Results}

Table~\ref{SM-tab:fpga-protocol} records FPGA and CPU validation coverage, and Table~\ref{SM-tab:pointnet2} gives the additional cross-backbone GPU result. Tables~\ref{SM-tab:fpga-full-raw} and~\ref{SM-tab:fpga-ppa} detail FPGA implementation results. Tables~\ref{SM-tab:external-fps-performance} and~\ref{SM-tab:external-fps-cost} report published hardware performance and cost evidence.

\begin{table*}[!t]
\caption{FPGA and same-SoC CPU validation coverage and supported evidence. Base-closure, PR8, and C0 counts are reported separately.}
\label{SM-tab:fpga-protocol}
\centering
\footnotesize
\setlength{\tabcolsep}{4pt}
\begin{tabularx}{\textwidth}{@{}>{\raggedright\arraybackslash}p{0.17\textwidth}
                                  >{\centering\arraybackslash}X
                                  >{\centering\arraybackslash}X
                                  >{\raggedright\arraybackslash}p{0.23\textwidth}@{}}
\toprule
Stage & Coverage & Observed result & Evidence supported \\
\midrule
Base host C++ regression & Six variants, 43 cases each, 24,084 ordered positions & All 258 variant--case executions matched & Functional agreement of the six base variants \\
Base C/RTL co-simulation & H1 and R8, six directed cases and 109 positions per design & All 10 RTL transactions per design completed & RTL agreement for the two original mechanism endpoints \\
Base formal board matrix & 240 groups and 29,480 invocations & 31,560,320/31,560,320 ordered positions matched & Board correctness, latency, and HP0 traffic for the six-configuration closure \\
PR8 host and C/RTL & 43 host cases and six directed RTL cases & 4,014 host positions and 109 RTL positions matched & Functional and RTL agreement of the intermediate mechanism point \\
PR8 physical board & Three pilot and five formal cold boots & 7,815 formal canonical PASS records, including 6,700 performance records & Separate board closure for partial residency \\
C0 same-SoC CPU reference & Two frozen inputs, three formal cold boots, 600 formal invocations & All 1,680,000 ordered positions matched & CPU full-call latency and ordered-index correctness \\
Post-route implementation & Seven full systems, one run per configuration & Timing met, zero failed or unrouted nets, and zero DRC errors & Resource, timing, and estimated-power results \\
\bottomrule
\end{tabularx}
\vspace{2pt}

\parbox{0.98\textwidth}{\footnotesize The base closure contains 43/43 valid cold boots and 280,812/280,812 strict checks. PR8 and C0 are reported as separate totals. The predefined completeness rule excludes one PR8 host log that lacks summary and completion markers. A complete passing boot supplies its replacement record. Board latency uses PS \texttt{XTime}. The PL-cycle count is $C_1-C_0$ from two free-running counter snapshots, and HP0 bytes come from APM counters. Vivado power is a vectorless on-chip estimate. Physical-board power was not measured.}
\end{table*}

\begin{table}[!t]
\caption{PointNet++-SSG ResidentFPS speedups over paired ordered-exact baselines on the full S3DIS Area-5 evaluation using an RTX 2080 Ti.}
\label{SM-tab:pointnet2}
\centering
\scriptsize
\setlength{\tabcolsep}{1pt}
\begin{tabular*}{\columnwidth}{@{\extracolsep{\fill}}lccc@{}}
\toprule
Boundary or check & \shortstack{Resident/\\reference} & \shortstack{Resident/\\CertSkip} & Scope and outcome \\
\midrule
Model forward & 2.4403 & 1.2924 & cumulative CUDA-event model time \\
Application wall & 2.3149 & 1.2666 & cumulative application boundary \\
Paired logits & -- & -- & all evaluated elements; 0 mismatch \\
\bottomrule
\end{tabular*}
\vspace{2pt}

\parbox{\columnwidth}{\footnotesize\raggedright Each timing ratio is the named baseline time divided by ResidentFPS time. CertSkip-FPS is remeasured in the same paired run. Ratios are cumulative over the 68-cloud full-Area-5 task protocol and are reported separately from the per-dataset GPU timing tables.}
\end{table}
\newpage

\begin{table*}[!b]
\caption{Complete six-configuration base-closure pooled medians at $N=8192$ and $M=2800$.}
\label{SM-tab:fpga-full-raw}
\centering
\footnotesize
\begin{tabular*}{0.74\textwidth}{@{\extracolsep{\fill}}lccccc@{}}
\toprule
Configuration & PEs & PL cycles & PS e2e (ms) & HP0 read (bytes) & HP0 write (bytes) \\
\midrule
H0: one-lane control & 1 & 23,018,855 & 230.239 & 98,304 & 11,200 \\
H1: external state & 8 & 151,686,205 & 1,517.041 & 366,968,832 & 91,761,600 \\
R1: resident & 1 & 23,046,832 & 230.519 & 98,304 & 11,200 \\
R2: resident & 2 & 11,604,532 & 116.084 & 98,304 & 11,200 \\
R4: resident & 4 & 5,916,957 & 59.203 & 98,304 & 11,200 \\
R8: resident & 8 & 3,140,357 & 31.434 & 98,304 & 11,200 \\
\bottomrule
\end{tabular*}
\vspace{2pt}

\parbox{0.98\textwidth}{\footnotesize R1--R8 are ResidentFPS configurations. H0 and H1 are author-constructed internal controls. H0 uses one unbanked lane with on-chip state, and H1 uses eight PEs with external state. D0 and D1 give identical pooled medians for every configuration. These pooled base-closure values are reported separately from the median-of-per-boot formal medians in Table~\ref{tab:fpga-ablation} of the main manuscript. PR8 performance follows the five-boot hierarchy reported in that table.}
\end{table*}

\begin{table*}[tp]
\caption{Single-run full-system post-route timing and resources for four ResidentFPS configurations and three internal controls under a common 10-ns target.}
\label{SM-tab:fpga-ppa}
\centering
\footnotesize
\begin{tabular*}{\textwidth}{@{\extracolsep{\fill}}lccccccc@{}}
\toprule
Configuration & Role & WNS (ns) & CLB LUTs & Registers & BRAM tiles & DSPs & Vectorless power (W) \\
\midrule
H0 & One-lane control & 4.153 & 12,432 & 14,964 & 43 & 20 & 3.479 \\
H1 & External-state control & 2.254 & 38,170 & 57,230 & 29 & 155 & 3.815 \\
PR8 & Partial-residency control & 1.876 & 38,067 & 56,980 & 41 & 154 & 3.822 \\
R1 & Resident & 4.026 & 13,010 & 16,157 & 43 & 20 & 3.493 \\
R2 & Resident & 4.205 & 15,146 & 19,131 & 45 & 40 & 3.523 \\
R4 & Resident & 3.418 & 19,425 & 24,915 & 45 & 78 & 3.585 \\
R8 & Resident & 2.957 & 28,215 & 36,817 & 45 & 154 & 3.757 \\
\bottomrule
\end{tabular*}
\vspace{2pt}

\parbox{0.97\textwidth}{\footnotesize R1--R8 are ResidentFPS configurations, while H0, H1, and PR8 are author-constructed internal controls. Power is the Vivado vectorless estimate of total on-chip power. Physical-board power was not measured. Each row represents one implementation run.}
\end{table*}

\begin{table*}[!t]
\caption{Acceleration strategies, sampling semantics, and validation evidence of representative FPS implementations.}
\label{SM-tab:fps-positioning}
\centering
\footnotesize
\setlength{\tabcolsep}{2.5pt}
\renewcommand{\arraystretch}{1.08}
\makebox[\textwidth][l]{%
\begin{tabularx}{\textwidth}{@{}
>{\raggedright\arraybackslash}p{0.16\textwidth}
>{\centering\arraybackslash}p{0.24\textwidth}
>{\centering\arraybackslash}p{0.14\textwidth}
>{\centering\arraybackslash}p{0.14\textwidth}
>{\raggedright\arraybackslash}X@{}}
\toprule
Implementation & Acceleration strategy & Sampling semantics & Platform & Validation evidence \\
\midrule
FMS-FPS~\cite{SM-guo2026fmsfps}
  & Multi-stage voxel search
  & Approximate
  & ZCU102 FPGA
  & Physical-board evaluation \\
NS-FPS~\cite{SM-zheng2026nsfps}
  & Neighbor-search-based cache updates
  & Vanilla-FPS equivalent$^{a}$
  & 28-nm ASIC
  & RTL simulation and synthesis \\
QuickFPS~\cite{SM-han2023quickfps}
  & Tree-guided bucket search
  & Unchanged sampling result$^{a}$
  & 28-nm ASIC
  & RTL simulation and synthesis \\
FuseFPS~\cite{SM-han2023fusefps}
  & Fused KD-tree construction and bucket sampling
  & Unchanged BFPS result$^{a}$
  & 28-nm ASIC
  & RTL simulation and synthesis \\
AMB-FPS-v0~\cite{SM-zhou2024multistream}
  & Multi-stream block-wise sampling
  & Approximate
  & 28-nm ASIC
  & Post-synthesis simulation \\
\midrule
\textbf{ResidentFPS--GPU}
  & Resident cooperative scans with exact fallback
  & Ordered-exact$^{b}$
  & RTX 2080 Ti / RTX 4090$^{c}$
  & Matched model and FPS timing, ordered-index checks, and complete-split task evaluation \\
\textbf{ResidentFPS--FPGA (R8)}
  & Banked resident state and pipelined FP32 PEs
  & Ordered-exact$^{b}$
  & XCZU7EV FPGA
  & C++ regression, directed C/RTL co-simulation, post-route implementation, and physical-board evaluation$^{d}$ \\
\bottomrule
\end{tabularx}}
\vspace{2pt}

\parbox{0.985\textwidth}{\footnotesize\raggedright
$^{a}$Sampling-equivalence entries follow the contracts stated in the source papers. The QuickFPS row refers to its published ASIC flow. Table~\ref{tab:primary-gpu} evaluates its GPU adapter.
$^{b}$Ordered-exact denotes position-wise equality to the evaluated reference under the finite-FP32, fixed-initialization, total-order contract in Section~\ref{sec:method}-A.
$^{c}$The RTX 2080 Ti is the main timing platform. The RTX 4090 evaluates PointNeXt-L transfer with the frozen routing policy and cost-model coefficients. GPU timing and task-accuracy provenance follow Tables~\ref{tab:primary-gpu} and~\ref{tab:main}.
$^{d}$FPGA board evaluation uses the frozen D0/D1 operator vectors over 20 tested shapes. The compiled capacity is $B=1$, $N\leq8192$, and $M\leq2800$. Detailed validation coverage appears in Table~\ref{SM-tab:fpga-protocol}.}
\end{table*}

\begin{table*}[!t]
\caption{Published FPS-accelerator performance under each native workload and timing boundary. Algorithms, technologies, frequencies, and timing scopes remain unnormalized.}
\label{SM-tab:external-fps-performance}
\centering
\scriptsize
\setlength{\tabcolsep}{2.4pt}
\renewcommand{\arraystretch}{1.04}
\begin{tabularx}{\textwidth}{@{}>{\raggedright\arraybackslash}p{0.115\textwidth} >{\centering\arraybackslash}p{0.12\textwidth} >{\centering\arraybackslash}p{0.10\textwidth} >{\centering\arraybackslash}p{0.19\textwidth} >{\centering\arraybackslash}p{0.067\textwidth} >{\centering\arraybackslash}p{0.145\textwidth} >{\raggedright\arraybackslash}X@{}}
\toprule
Method & Semantics & Evidence & Native workload & Latency & Native rate metric & Timing boundary \\
\midrule
FMS-FPS~\cite{SM-guo2026fmsfps}
  & Approx. multi-stage
  & FPGA board
  & KITTI, $120\mathrm{K}\!\to\!30\mathrm{K}^{\dagger}$ (25\%)
  & 5.98 ms
  & 19.61 Mpts/s
  & DMA, voxelization, compression, sampling, DMA \\
NS-FPS~\cite{SM-zheng2026nsfps}
  & Vanilla-equivalent$^{a}$
  & ASIC sim. + synth.
  & SemanticKITTI, $120\mathrm{K}\!\to\!30\mathrm{K}$ (25\%)
  & 11.90 ms$^{\ddagger}$
  & NR
  & Init., neighbor search, max find \\
QuickFPS~\cite{SM-han2023quickfps}
  & Unchanged result$^{a}$
  & ASIC sim. + synth.
  & SemanticKITTI, $120\mathrm{K}\!\to\!30\mathrm{K}^{\dagger}$ (25\%)
  & NR
  & NR
  & CPU tree and ASIC sampler, host transfer NR \\
FuseFPS~\cite{SM-han2023fusefps}
  & Unchanged BFPS$^{a}$
  & ASIC sim. + synth.
  & SemanticKITTI, $120\mathrm{K}\!\to\!30\mathrm{K}^{\dagger}$ (25\%)
  & NR
  & NR
  & Fused tree and sampler, host transfer NR \\
AMB-FPS-v0~\cite{SM-zhou2024multistream}
  & Approx. block-wise
  & ASIC post-synth.
  & ModelNet40, $1{,}024\!\to\!512$ (50\%)
  & 0.005 ms
  & NR
  & Predictor and sampler, host transfer NR \\
  &
  &
  & S3DIS Area-5, $24\mathrm{K}\!\to\!\mathrm{NR}$
  & 1.401 ms
  & NR
  & Predictor and sampler, host transfer NR \\
\midrule
\method{}-R8
  & Ordered exact$^{b}$
  & FPGA board
  & Frozen D0/D1, $4{,}096\!\to\!1{,}024$ (25\%)
  & 6.296 ms
  & 665.535 M req. upd./s$^{\S}$
  & PS end to end$^{c}$ \\
\method{}-R8
  & Ordered exact$^{b}$
  & FPGA board
  & Frozen D0/D1, $8{,}192\!\to\!2{,}800$ (34.1797\%)
  & 31.434 ms
  & 729.446 M req. upd./s$^{\S}$
  & PS end to end$^{c}$ \\
\bottomrule
\end{tabularx}
\vspace{2pt}

\parbox{0.985\textwidth}{\footnotesize
$^{a}$The source reports result equivalence or an unchanged sample under its own initialization, numerical, and equal-distance tie rules. These conventions are not established as equivalent to the ResidentFPS contract.
$^{b}$ResidentFPS equality is position-wise under the evaluated finite-FP32, fixed-initialization, total-order contract.
$^{c}$The boundary includes buffer initialization, cache maintenance, register setup, accelerator execution, polling, and output invalidation. It excludes boot, SD loading, UART, JTAG, and host comparison.
$^{\dagger}$The output count is derived from the source-reported input and sampling rate.
$^{\ddagger}$The value is the sum of source-reported 1.02-, 9.23-, and 1.65-ms components.
$^{\S}$Required-update rate is $N(M-1)/T_{\mathrm{PS\ e2e}}$. Reduced-search Mpts/s is a different metric.
FMS-FPS latency and throughput are quoted separately from the source and cannot be directly reconciled using the displayed workload.
NR denotes information that is unreported or unverifiable in the primary source. Native latency and rate characterize each design under its own boundary and do not define a cross-design speed ranking.}
\end{table*}

\begin{table*}[!t]
\caption{Implementation cost of published dedicated FPS accelerators. Physical-FPGA resources and synthesized-ASIC costs remain in separate panels.}
\label{SM-tab:external-fps-cost}
\centering
\scriptsize
\setlength{\tabcolsep}{3.5pt}

\resizebox{\textwidth}{!}{%
\begin{tabular}{@{}l c c c c c c c l@{}}
\toprule
\multicolumn{9}{@{}l}{\textbf{(a) Physical-FPGA implementations}} \\
Method & Device & Numeric & MHz & LUT & Reg./FF & BRAM & DSP & Power evidence \\
\midrule
FMS-FPS~\cite{SM-guo2026fmsfps}
  & ZCU102 & NR & 150
  & 149,696 & 269,385 FF & 733 & 770
  & 3.43-W measured PL power \\
\method{}-R8
  & XCZU7EV & FP32 & 99.99$^{d}$
  & 28,215 & 36,817 CLB registers & 45 & 154
  & 3.757-W Vivado vectorless estimate \\
\bottomrule
\end{tabular}}

\vspace{4pt}
\resizebox{\textwidth}{!}{%
\begin{tabular}{@{}l c c c c c l@{}}
\toprule
\multicolumn{7}{@{}l}{\textbf{(b) Dedicated synthesized-ASIC implementations}} \\
Method & Process & MHz & Area (mm$^2$) & SRAM & Power & Evidence and qualification \\
\midrule
NS-FPS~\cite{SM-zheng2026nsfps}
  & 28 nm & NR & 2.075
  & capacity NR$^{e}$ & 2.49743 W$^{f}$
  & RTL, synthesis, and DRAM model. No silicon \\
QuickFPS~\cite{SM-han2023quickfps}
  & 28 nm & 1,000 & 0.596
  & 66 KB & 1.4205 W
  & RTL, synthesis, CACTI, and DRAM model. No silicon \\
FuseFPS~\cite{SM-han2023fusefps}
  & 28 nm & 1,000 & 0.672
  & 75 KB & 1.392 W$^{g}$
  & SAIF, synthesis, and DRAM model. No silicon \\
AMB-FPS-v0 (1K)~\cite{SM-zhou2024multistream}
  & TSMC 28-nm HPC+ & 200 & 1.85
  & 8 KB & 18.74 mW$^{h}$
  & NC-Sim and Genus post-synthesis estimate \\
AMB-FPS-v0 (24K)~\cite{SM-zhou2024multistream}
  & TSMC 28-nm HPC+ & 200 & 4.63
  & 192 KB & 18.74 mW$^{h}$
  & NC-Sim and Genus post-synthesis estimate \\
\bottomrule
\end{tabular}}
\vspace{2pt}

\parbox{0.985\textwidth}{\footnotesize
$^{d}$Firmware reports a 99.99-MHz clock. No external frequency-meter calibration was performed. The exact device package suffix remains unverified.
$^{e}$NS-FPS reports 1.907 mm$^2$ of SRAM area without an aggregate SRAM capacity.
$^{f}$NS-FPS reports 2.49743 W overall, while its listed components total 2.54232 W. We use the source-reported total and omit derived efficiency.
$^{g}$The source does not specify the boundary of the 1.392-W FuseFPS value.
$^{h}$The AMB-FPS power equation does not reproduce the tabulated values. We report the source table unchanged.
FMS-FPS reports sensor-measured power, whereas ResidentFPS reports a Vivado vectorless estimate. The table provides no measured energy ranking. FPGA resource counts remain device-native. FPGA and ASIC costs remain separate without cross-technology area normalization.}
\end{table*}

%% file: references_supplementary.tex

%% file: ResidentFPS_arXiv.bbl
\begin{thebibliography}{10}
\providecommand{\url}[1]{#1}
\csname url@samestyle\endcsname
\providecommand{\newblock}{\relax}
\providecommand{\bibinfo}[2]{#2}
\providecommand{\BIBentrySTDinterwordspacing}{\spaceskip=0pt\relax}
\providecommand{\BIBentryALTinterwordstretchfactor}{4}
\providecommand{\BIBentryALTinterwordspacing}{\spaceskip=\fontdimen2\font plus
\BIBentryALTinterwordstretchfactor\fontdimen3\font minus
  \fontdimen4\font\relax}
\providecommand{\BIBforeignlanguage}[2]{{%
\expandafter\ifx\csname l@#1\endcsname\relax
\typeout{** WARNING: IEEEtran.bst: No hyphenation pattern has been}%
\typeout{** loaded for the language `#1'. Using the pattern for}%
\typeout{** the default language instead.}%
\else
\language=\csname l@#1\endcsname
\fi
#2}}
\providecommand{\BIBdecl}{\relax}
\BIBdecl

\bibitem{qi2017pointnetpp}
C.~R. Qi, L.~Yi, H.~Su, and L.~J. Guibas, ``{PointNet++}: Deep hierarchical
  feature learning on point sets in a metric space,'' in \emph{Advances in
  Neural Information Processing Systems}, vol.~30, 2017.

\bibitem{qian2022pointnext}
G.~Qian, Y.~Li, H.~Peng, J.~Mai, H.~Hammoud, M.~Elhoseiny, and B.~Ghanem,
  ``{PointNeXt}: Revisiting {PointNet++} with improved training and scaling
  strategies,'' in \emph{Advances in Neural Information Processing Systems},
  vol.~35, 2022, pp. 23\,192--23\,204.

\bibitem{deng2023pointvector}
X.~Deng, W.~Zhang, Q.~Ding, and X.~Zhang, ``{PointVector}: A vector
  representation in point cloud analysis,'' in \emph{Proceedings of the
  IEEE/CVF Conference on Computer Vision and Pattern Recognition}, 2023, pp.
  9455--9465.

\bibitem{dovrat2019learning}
O.~Dovrat, I.~Lang, and S.~Avidan, ``Learning to sample,'' in \emph{Proceedings
  of the IEEE/CVF Conference on Computer Vision and Pattern Recognition}, 2019,
  pp. 2760--2769.

\bibitem{lang2020samplenet}
I.~Lang, A.~Manor, and S.~Avidan, ``{SampleNet}: Differentiable point cloud
  sampling,'' in \emph{Proceedings of the IEEE/CVF Conference on Computer
  Vision and Pattern Recognition}, 2020, pp. 7578--7588.

\bibitem{yan2020pointasnl}
X.~Yan, C.~Zheng, Z.~Li, S.~Wang, and S.~Cui, ``{PointASNL}: Robust point
  clouds processing using nonlocal neural networks with adaptive sampling,'' in
  \emph{Proceedings of the IEEE/CVF Conference on Computer Vision and Pattern
  Recognition}, 2020, pp. 5589--5598.

\bibitem{nezhadarya2020adaptive}
E.~Nezhadarya, E.~Taghavi, R.~Razani, B.~Liu, and J.~Luo, ``Adaptive
  hierarchical down-sampling for point cloud classification,'' in
  \emph{Proceedings of the IEEE/CVF Conference on Computer Vision and Pattern
  Recognition}, 2020, pp. 12\,956--12\,964.

\bibitem{zhou2024multistream}
C.~Zhou, Y.~Fu, Y.~Ma, E.~Han, Y.~He, and H.~Jiao, ``Adjustable multi-stream
  block-wise farthest point sampling acceleration in point cloud analysis,''
  \emph{{IEEE} Trans. Circuits Syst. {II}, Exp. Briefs}, vol.~71, no.~7, pp.
  3523--3527, Jul. 2024.

\bibitem{fu2026flashfps}
Y.~Fu \emph{et~al.}, ``{FlashFPS}: Efficient farthest point sampling for
  large-scale point clouds via pruning and caching,'' in \emph{Proc. 63rd
  {ACM/IEEE} Des. Automat. Conf. ({DAC})}, 2026, pp. 1--7.

\bibitem{guo2026fmsfps}
C.~Guo, T.~Liu, S.~Chen, Y.~Hu, Z.~Zhou, S.~Zhang, H.~Sun, and Y.~Ha,
  ``{FMS-FPS}: An {FPGA}-based fast multi-stage farthest point sampling
  accelerator with optimized search space and latency,'' \emph{IEEE
  Transactions on Circuits and Systems I: Regular Papers}, vol.~73, no.~11, pp.
  8029--8042, 2026.

\bibitem{lian2023ptracc}
Y.~Lian, X.~Yang, K.~Hong, Y.~Wang, G.~Dai, and N.~Xu, ``A point transformer
  accelerator with fine-grained pipelines and distribution-aware dynamic
  {FPS},'' in \emph{Proceedings of the IEEE/ACM International Conference on
  Computer Aided Design}, 2023, pp. 1--9.

\bibitem{han2023quickfps}
M.~Han, L.~Wang, L.~Xiao, H.~Zhang, C.~Zhang, X.~Xu, and J.~Zhu, ``{QuickFPS}:
  Architecture and algorithm co-design for farthest point sampling in
  large-scale point clouds,'' \emph{IEEE Transactions on Computer-Aided Design
  of Integrated Circuits and Systems}, vol.~42, no.~11, pp. 4011--4024, 2023.

\bibitem{han2023fusefps}
M.~Han, L.~Wang, L.~Xiao, H.~Zhang, C.~Zhang, X.~Xie, S.~Zheng, and J.~Dong,
  ``{FuseFPS}: Accelerating farthest point sampling with fusing {KD}-tree
  construction for point clouds,'' in \emph{2024 29th Asia and South Pacific
  Design Automation Conference (ASP-DAC)}, 2024, pp. 238--243.

\bibitem{zheng2026nsfps}
J.~Zheng, S.~Yang, S.~He, Q.~Liu, and C.~Chen, ``{NS-FPS}: Accelerating
  farthest point sampling via neighbor search in large-scale point clouds,'' in
  \emph{2026 ACM/IEEE 53rd Annual International Symposium on Computer
  Architecture (ISCA)}, 2026, pp. 1211--1225.

\bibitem{yu2026radiusfps}
Z.~Yu, X.~Li, Q.~Chang, and J.~Miyazaki, ``{RadiusFPS}: Efficient farthest
  point sampling on {CPU}s and {GPU}s via spherical voxel pruning,'' 2026,
  {arXiv:2606.06255}.

\bibitem{zhao2026certskip}
\BIBentryALTinterwordspacing
M.~Zhao, W.~Mao, and Z.~Wang, ``{CertSkip-FPS}: Certified update skipping with
  fused scale-adaptive execution for exact farthest point sampling,'' in
  \emph{Proceedings of the AAAI Conference on Artificial Intelligence}, 2027,
  to be published. [Online]. Available: \url{https://arxiv.org/abs/2612.26257}
\BIBentrySTDinterwordspacing

\bibitem{gonzalez1985clustering}
T.~F. Gonzalez, ``Clustering to minimize the maximum intercluster distance,''
  \emph{Theoretical Computer Science}, vol.~38, pp. 293--306, 1985.

\bibitem{thomas2019kpconv}
H.~Thomas, C.~R. Qi, J.-E. Deschaud, B.~Marcotegui, F.~Goulette, and L.~J.
  Guibas, ``{KPConv}: Flexible and deformable convolution for point clouds,''
  in \emph{Proceedings of the IEEE/CVF International Conference on Computer
  Vision}, 2019, pp. 6411--6420.

\bibitem{hu2020randlanet}
Q.~Hu, B.~Yang, L.~Xie, S.~Rosa, Y.~Guo, Z.~Wang, N.~Trigoni, and A.~Markham,
  ``{RandLA-Net}: Efficient semantic segmentation of large-scale point
  clouds,'' in \emph{Proceedings of the IEEE/CVF Conference on Computer Vision
  and Pattern Recognition}, 2020, pp. 11\,108--11\,117.

\bibitem{zhao2021pointtransformer}
H.~Zhao, L.~Jiang, J.~Jia, P.~H.~S. Torr, and V.~Koltun, ``Point transformer,''
  in \emph{Proceedings of the IEEE/CVF International Conference on Computer
  Vision}, 2021, pp. 16\,259--16\,268.

\bibitem{wu2024ptv3}
X.~Wu, L.~Jiang, P.-S. Wang, Z.~Liu, X.~Liu, Y.~Qiao, W.~Ouyang, T.~He, and
  H.~Zhao, ``Point transformer {V3}: Simpler, faster, stronger,'' in
  \emph{Proceedings of the IEEE/CVF Conference on Computer Vision and Pattern
  Recognition}, 2024, pp. 4840--4851.

\bibitem{qian2023openpoints}
\BIBentryALTinterwordspacing
G.~Qian. {OpenPoints}. GitHub repository. {Accessed: Dec. 18, 2026}. [Online].
  Available: \url{https://github.com/guochengqian/openpoints}
\BIBentrySTDinterwordspacing

\bibitem{gupta2012persistent}
K.~Gupta, J.~A. Stuart, and J.~D. Owens, ``A study of persistent threads style
  {GPU} programming for {GPGPU} workloads,'' in \emph{Proc. Innovative Parallel
  Comput. ({InPar})}, 2012, pp. 1--14.

\bibitem{yu2026torchfps}
\BIBentryALTinterwordspacing
F.~Yu, ``{torch-fps},'' PyPI, version 0.6.0, Sep. 2026, accessed: Dec. 18,
  2026. [Online]. Available: \url{https://pypi.org/project/torch-fps/0.6.0/}
\BIBentrySTDinterwordspacing

\bibitem{nvidia2026cuda}
\BIBentryALTinterwordspacing
{NVIDIA Corporation}, \emph{{CUDA} Programming Guide, Release 13.2}, 2026,
  {Accessed: Dec. 18, 2026}. [Online]. Available:
  \url{https://docs.nvidia.com/cuda/archive/13.2.0/cuda-programming-guide/}
\BIBentrySTDinterwordspacing

\bibitem{cong2011hls}
J.~Cong, B.~Liu, S.~Neuendorffer, J.~Noguera, K.~Vissers, and Z.~Zhang,
  ``High-level synthesis for {FPGA}s: From prototyping to deployment,''
  \emph{IEEE Transactions on Computer-Aided Design of Integrated Circuits and
  Systems}, vol.~30, no.~4, pp. 473--491, 2011.

\bibitem{amd2025vitis}
{Advanced Micro Devices, Inc.}, \emph{{Vitis High-Level Synthesis User Guide}
  ({UG1399})}, 2025, version 2025.1.

\bibitem{lin2021pointacc}
Y.~Lin, Z.~Zhang, H.~Tang, H.~Wang, and S.~Han, ``{PointAcc}: Efficient point
  cloud accelerator,'' in \emph{Proc. 54th Annu. {IEEE/ACM} Int. Symp.
  Microarchitecture ({MICRO})}, 2021, pp. 449--461.

\bibitem{yang2023mars}
X.~Yang, T.~Fu, G.~Dai, S.~Zeng, K.~Zhong, K.~Hong, and Y.~Wang, ``An efficient
  accelerator for point-based and voxel-based point cloud neural networks,'' in
  \emph{Proceedings of the 60th ACM/IEEE Design Automation Conference}, 2023,
  pp. 1--6.

\bibitem{armeni2016s3dis}
I.~Armeni, O.~Sener, A.~R. Zamir, H.~Jiang, I.~Brilakis, M.~Fischer, and
  S.~Savarese, ``{3D} semantic parsing of large-scale indoor spaces,'' in
  \emph{Proceedings of the IEEE Conference on Computer Vision and Pattern
  Recognition}, 2016, pp. 1534--1543.

\bibitem{dai2017scannet}
A.~Dai, A.~X. Chang, M.~Savva, M.~Halber, T.~Funkhouser, and M.~Nie{\ss}ner,
  ``{ScanNet}: Richly-annotated {3D} reconstructions of indoor scenes,'' in
  \emph{Proceedings of the IEEE Conference on Computer Vision and Pattern
  Recognition}, 2017, pp. 5828--5839.

\bibitem{behley2019semantickitti}
J.~Behley, M.~Garbade, A.~Milioto, J.~Quenzel, S.~Behnke, C.~Stachniss, and
  J.~Gall, ``{SemanticKITTI}: A dataset for semantic scene understanding of
  {LiDAR} sequences,'' in \emph{Proceedings of the IEEE/CVF International
  Conference on Computer Vision}, 2019, pp. 9297--9307.

\bibitem{amdahl1967validity}
G.~M. Amdahl, ``Validity of the single processor approach to achieving large
  scale computing capabilities,'' in \emph{Proceedings of the Spring Joint
  Computer Conference}, 1967, pp. 483--485.

\bibitem{wu20153dshapenets}
Z.~Wu, S.~Song, A.~Khosla, F.~Yu, L.~Zhang, X.~Tang, and J.~Xiao, ``{3D
  ShapeNets}: A deep representation for volumetric shapes,'' in
  \emph{Proceedings of the IEEE Conference on Computer Vision and Pattern
  Recognition}, 2015, pp. 1912--1920.

\end{thebibliography}

\begin{thebibliography}{1}
\providecommand{\url}[1]{#1}
\csname url@samestyle\endcsname
\providecommand{\newblock}{\relax}
\providecommand{\bibinfo}[2]{#2}
\providecommand{\BIBentrySTDinterwordspacing}{\spaceskip=0pt\relax}
\providecommand{\BIBentryALTinterwordstretchfactor}{4}
\providecommand{\BIBentryALTinterwordspacing}{\spaceskip=\fontdimen2\font plus
\BIBentryALTinterwordstretchfactor\fontdimen3\font minus
  \fontdimen4\font\relax}
\providecommand{\BIBforeignlanguage}[2]{{%
\expandafter\ifx\csname l@#1\endcsname\relax
\typeout{** WARNING: IEEEtran.bst: No hyphenation pattern has been}%
\typeout{** loaded for the language `#1'. Using the pattern for}%
\typeout{** the default language instead.}%
\else
\language=\csname l@#1\endcsname
\fi
#2}}
\providecommand{\BIBdecl}{\relax}
\BIBdecl

\bibitem{SM-guo2026fmsfps}
C.~Guo, T.~Liu, S.~Chen, Y.~Hu, Z.~Zhou, S.~Zhang, H.~Sun, and Y.~Ha,
  ``{FMS-FPS}: An {FPGA}-based fast multi-stage farthest point sampling
  accelerator with optimized search space and latency,'' \emph{IEEE
  Transactions on Circuits and Systems I: Regular Papers}, vol.~73, no.~11, pp.
  8029--8042, 2026.

\bibitem{SM-zheng2026nsfps}
J.~Zheng, S.~Yang, S.~He, Q.~Liu, and C.~Chen, ``{NS-FPS}: Accelerating
  farthest point sampling via neighbor search in large-scale point clouds,'' in
  \emph{2026 ACM/IEEE 53rd Annual International Symposium on Computer
  Architecture (ISCA)}, 2026, pp. 1211--1225.

\bibitem{SM-han2023quickfps}
M.~Han, L.~Wang, L.~Xiao, H.~Zhang, C.~Zhang, X.~Xu, and J.~Zhu, ``{QuickFPS}:
  Architecture and algorithm co-design for farthest point sampling in
  large-scale point clouds,'' \emph{IEEE Transactions on Computer-Aided Design
  of Integrated Circuits and Systems}, vol.~42, no.~11, pp. 4011--4024, 2023.

\bibitem{SM-han2023fusefps}
M.~Han, L.~Wang, L.~Xiao, H.~Zhang, C.~Zhang, X.~Xie, S.~Zheng, and J.~Dong,
  ``{FuseFPS}: Accelerating farthest point sampling with fusing {KD}-tree
  construction for point clouds,'' in \emph{2024 29th Asia and South Pacific
  Design Automation Conference (ASP-DAC)}, 2024, pp. 238--243.

\bibitem{SM-zhou2024multistream}
C.~Zhou, Y.~Fu, Y.~Ma, E.~Han, Y.~He, and H.~Jiao, ``Adjustable multi-stream
  block-wise farthest point sampling acceleration in point cloud analysis,''
  \emph{{IEEE} Trans. Circuits Syst. {II}, Exp. Briefs}, vol.~71, no.~7, pp.
  3523--3527, Jul. 2024.

\bibitem{SM-zhao2026certskip}
\BIBentryALTinterwordspacing
M.~Zhao, W.~Mao, and Z.~Wang, ``{CertSkip-FPS}: Certified update skipping with
  fused scale-adaptive execution for exact farthest point sampling,'' in
  \emph{Proceedings of the AAAI Conference on Artificial Intelligence}, 2027,
  to be published. [Online]. Available: \url{https://arxiv.org/abs/2612.26257}
\BIBentrySTDinterwordspacing

\end{thebibliography}
